\pdfoutput=1
\documentclass{article}

\usepackage{PRIMEarxiv}
\makeatletter
\renewenvironment{table}
  {\setlength{\abovecaptionskip}{9pt}\setlength{\belowcaptionskip}{0pt}\@float{table}}
  {\end@float}
\makeatother

\usepackage[utf8]{inputenc}
\usepackage[T1]{fontenc}
\usepackage{amssymb}
\usepackage{amsmath}
\usepackage{booktabs}
\usepackage{array}
\usepackage{float}
\usepackage{placeins}
\usepackage{microtype}
\usepackage{graphicx}
\usepackage{xcolor}
\usepackage{xspace}
\usepackage{enumitem}
\usepackage{fontawesome5}
\usepackage{fancyhdr}
\usepackage[round]{natbib}
\usepackage{url}
\usepackage{xurl}
\usepackage{hyperref}
\hypersetup{colorlinks=true, linkcolor=blue, citecolor=blue, urlcolor=blue}
\hypersetup{pdftitle={Asking or Confirming? How People and Simulated Users Answer AI Agents' Clarifying Questions},
  pdfauthor={Zihan Chen, Di Zhu, Zixuan Li, Lei Nico Zheng},
  pdfkeywords={clarifying questions, clarification seeking, LLM agents, coding agents, user simulation, simulated users, assistant bias, human-in-the-loop, underspecification, agent evaluation}}

\xspaceaddexceptions{\%]}
\newcommand{\ActAucDev}{0.67\xspace}
\newcommand{\ActAucGen}{0.63\xspace}
\newcommand{\ActDropDev}{74\%\xspace}
\newcommand{\ActDropGen}{51\%\xspace}
\newcommand{\ActOffDev}{2\%\xspace}
\newcommand{\ActOffGen}{3\%\xspace}
\newcommand{\AgainDistDev}{0.69\xspace}
\newcommand{\AgainDistGen}{1.22\xspace}
\newcommand{\AgainDistStatedDev}{0.19\xspace}
\newcommand{\AgainDistStatedDevHi}{0.27\xspace}
\newcommand{\AgainDistStatedDevLo}{0.12\xspace}
\newcommand{\AgainDistStatedGen}{0.41\xspace}
\newcommand{\AgainDistStatedGenHi}{0.47\xspace}
\newcommand{\AgainDistStatedGenLo}{0.34\xspace}
\newcommand{\AgainFormatDev}{0.08\xspace}
\newcommand{\AgainFormatGen}{0.09\xspace}
\newcommand{\AgainOneDev}{0.77\xspace}
\newcommand{\AgainOneGen}{1.30\xspace}
\newcommand{\AgainStatedDev}{0.50\xspace}
\newcommand{\AgainStatedGen}{0.81\xspace}
\newcommand{\AgreeDevMax}{75\%\xspace}
\newcommand{\AgreeDevMin}{66\%\xspace}
\newcommand{\AgreeGenMax}{54\%\xspace}
\newcommand{\AgreeGenMin}{46\%\xspace}
\newcommand{\AgreeOpusMarked}{79\%\xspace}
\newcommand{\AgreeOpusUnmarked}{71\%\xspace}
\newcommand{\AllFirstDev}{52\%\xspace}
\newcommand{\AllFirstGen}{19\%\xspace}
\newcommand{\AllFirstSepDev}{51\%\xspace}
\newcommand{\AllFirstSepGen}{15\%\xspace}
\newcommand{\AllPeople}{3{,}281\xspace}
\newcommand{\AllQ}{21{,}289\xspace}
\newcommand{\AloneAllDev}{212\xspace}
\newcommand{\AloneAllGen}{592\xspace}
\newcommand{\AloneDev}{73\%\xspace}
\newcommand{\AloneDevChance}{40\%\xspace}
\newcommand{\AloneDevPeople}{16\xspace}
\newcommand{\AloneDevRest}{48\%\xspace}
\newcommand{\AloneDevTop}{89\xspace}
\newcommand{\AloneFirstNDev}{106\xspace}
\newcommand{\AloneFirstNGen}{163\xspace}
\newcommand{\AloneGen}{59\%\xspace}
\newcommand{\AloneGenAll}{51\%\xspace}
\newcommand{\AloneGenChance}{32\%\xspace}
\newcommand{\AloneLaterNGen}{114\xspace}
\newcommand{\AloneOtherNGen}{43\xspace}
\newcommand{\AloneSeenDev}{145\xspace}
\newcommand{\AloneSeenGen}{320\xspace}
\newcommand{\AltMenuDevOpus}{11.8\xspace}
\newcommand{\AltMenuGenOpus}{16.1\xspace}
\newcommand{\AskMax}{57\%\xspace}
\newcommand{\AskMin}{10\%\xspace}
\newcommand{\AskSlopeConfirm}{0.4\xspace}
\newcommand{\AskSlopeConfirmHi}{2.0\xspace}
\newcommand{\AskSlopeConfirmLo}{\ensuremath{-}1.4\xspace}
\newcommand{\AskSlopeOpen}{\ensuremath{-}0.2\xspace}
\newcommand{\AskSlopeOpenHi}{2.0\xspace}
\newcommand{\AskSlopeOpenLo}{\ensuremath{-}2.6\xspace}
\newcommand{\AskSlopeRedirect}{\ensuremath{-}0.2\xspace}
\newcommand{\AskSlopeRedirectHi}{2.1\xspace}
\newcommand{\AskSlopeRedirectLo}{\ensuremath{-}2.2\xspace}
\newcommand{\AsksBackAll}{73\xspace}
\newcommand{\AsksBackTyped}{one\xspace}
\newcommand{\BingPanesThree}{16{,}793\xspace}
\newcommand{\BingThreeOne}{59\xspace}
\newcommand{\BingThreeThree}{15\xspace}
\newcommand{\BingThreeTwo}{26\xspace}
\newcommand{\BothDiffDev}{2.3\xspace}
\newcommand{\BothDiffDevHi}{5.8\xspace}
\newcommand{\BothDiffDevLo}{\ensuremath{-}1.4\xspace}
\newcommand{\BothDiffGen}{3.4\xspace}
\newcommand{\BothDiffGenHi}{7.1\xspace}
\newcommand{\BothDiffGenLo}{\ensuremath{-}0.5\xspace}
\newcommand{\BothHumDev}{75\%\xspace}
\newcommand{\BothHumGen}{49\%\xspace}
\newcommand{\BothHumOnlyDev}{10\%\xspace}
\newcommand{\BothHumOnlyGen}{14\%\xspace}
\newcommand{\BothNDev}{705\xspace}
\newcommand{\BothNGen}{899\xspace}
\newcommand{\BothOffDev}{7\xspace}
\newcommand{\BothOffGen}{21\xspace}
\newcommand{\BothSameLaterDev}{81\%\xspace}
\newcommand{\BothSameLaterGen}{62\%\xspace}
\newcommand{\BothSimDev}{77\%\xspace}
\newcommand{\BothSimGen}{53\%\xspace}
\newcommand{\BothSimOnlyDev}{12\%\xspace}
\newcommand{\BothSimOnlyGen}{18\%\xspace}
\newcommand{\CallKeptClsDev}{88\%\xspace}
\newcommand{\CallKeptClsGen}{79\%\xspace}
\newcommand{\CallKeptOpusDev}{91\%\xspace}
\newcommand{\CallKeptOpusGen}{85\%\xspace}
\newcommand{\CallLeadDev}{3.3\xspace}
\newcommand{\CallLeadDevHi}{8.1\xspace}
\newcommand{\CallLeadDevLo}{\ensuremath{-}1.0\xspace}
\newcommand{\CallLeadGen}{6.2\xspace}
\newcommand{\CallLeadGenHi}{11.0\xspace}
\newcommand{\CallLeadGenLo}{1.2\xspace}
\newcommand{\CallMissedOpusDev}{13\%\xspace}
\newcommand{\CallMissedOpusGen}{39\%\xspace}
\newcommand{\CallMoreKeptDev}{85\%\xspace}
\newcommand{\CallMoreKeptGen}{82\%\xspace}
\newcommand{\CallNDev}{599\xspace}
\newcommand{\CallNGen}{599\xspace}
\newcommand{\CallOneKeptDev}{93\%\xspace}
\newcommand{\CallOneKeptGen}{88\%\xspace}
\newcommand{\CallPosDev}{38\%\xspace}
\newcommand{\CallPosGen}{64\%\xspace}
\newcommand{\ChatAsksDev}{41\%\xspace}
\newcommand{\ChatElseGen}{50\%\xspace}
\newcommand{\ChkLongDev}{1.8\xspace}
\newcommand{\ChkLongGen}{\ensuremath{-}1.0\xspace}
\newcommand{\ChkLongSonnetDev}{1.8\xspace}
\newcommand{\ChkLongSonnetGen}{1.4\xspace}
\newcommand{\ChkPredictDev}{0.4\xspace}
\newcommand{\ChkPredictGen}{0.7\xspace}
\newcommand{\ChoiceFirst}{1.4\xspace}
\newcommand{\ChoiceFirstHi}{1.6\xspace}
\newcommand{\ChoiceFirstLo}{1.1\xspace}
\newcommand{\ChoiceMark}{3.7\xspace}
\newcommand{\ChoiceMarkHi}{5.2\xspace}
\newcommand{\ChoiceMarkLo}{2.5\xspace}
\newcommand{\ChoiceN}{1{,}197\xspace}
\newcommand{\ChoiceOneFirst}{1.6\xspace}
\newcommand{\ChoiceOneMark}{3.8\xspace}
\newcommand{\ChoiceRawFirst}{2.2\xspace}
\newcommand{\ChoiceRawMark}{4.8\xspace}
\newcommand{\ChoiceThreeFirst}{1.3\xspace}
\newcommand{\ChoiceThreeMark}{3.4\xspace}
\newcommand{\ChoiceTwoFirst}{1.4\xspace}
\newcommand{\ChoiceTwoMark}{3.5\xspace}
\newcommand{\ClickDevUOne}{63\xspace}
\newcommand{\ClickDevUThree}{17\xspace}
\newcommand{\ClickDevUTwo}{21\xspace}
\newcommand{\ClickGenOne}{51\xspace}
\newcommand{\ClickGenThree}{24\xspace}
\newcommand{\ClickGenTwo}{25\xspace}
\newcommand{\ContraFirst}{31\%\xspace}
\newcommand{\ContraN}{135\xspace}
\newcommand{\ContraVoted}{50\%\xspace}
\newcommand{\DefAmendFirstDev}{48\%\xspace}
\newcommand{\DefAmendFirstGen}{40\%\xspace}
\newcommand{\DefDiffersDev}{43\%\xspace}
\newcommand{\DefDiffersGen}{53\%\xspace}
\newcommand{\DefRedirectDev}{28\%\xspace}
\newcommand{\DefRedirectGen}{44\%\xspace}
\newcommand{\DevChatCalls}{540\xspace}
\newcommand{\DevChatTexts}{773\xspace}
\newcommand{\DevConfirm}{59\%\xspace}
\newcommand{\DevConfirmHi}{61\%\xspace}
\newcommand{\DevConfirmLo}{57\%\xspace}
\newcommand{\DevEmpty}{185\xspace}
\newcommand{\DevFirst}{58\%\xspace}
\newcommand{\DevFirstHi}{61\%\xspace}
\newcommand{\DevFirstLo}{56\%\xspace}
\newcommand{\DevFrom}{January 2026\xspace}
\newcommand{\DevIds}{299\xspace}
\newcommand{\DevMRedirect}{24\%\xspace}
\newcommand{\DevMarkFirst}{98\%\xspace}
\newcommand{\DevMarked}{46\%\xspace}
\newcommand{\DevOpen}{10\%\xspace}
\newcommand{\DevOpenHi}{11\%\xspace}
\newcommand{\DevOpenLo}{8\%\xspace}
\newcommand{\DevOther}{21\%\xspace}
\newcommand{\DevPeople}{443\xspace}
\newcommand{\DevQ}{11{,}026\xspace}
\newcommand{\DevRedirect}{31\%\xspace}
\newcommand{\DevRedirectHi}{33\%\xspace}
\newcommand{\DevRedirectLo}{29\%\xspace}
\newcommand{\DevSess}{2{,}563\xspace}
\newcommand{\DevTimeout}{27\xspace}
\newcommand{\DevTo}{September 2026\xspace}
\newcommand{\DevTyped}{21\%\xspace}
\newcommand{\DrawSameDev}{62\%\xspace}
\newcommand{\DrawSameGen}{45\%\xspace}
\newcommand{\DriftFirst}{3.2\xspace}
\newcommand{\DriftFirstSE}{0.6\xspace}
\newcommand{\DriftLeft}{2.8\xspace}
\newcommand{\DriftLeftSE}{1.3\xspace}
\newcommand{\DriftTyped}{2.5\xspace}
\newcommand{\DriftTypedSE}{0.5\xspace}
\newcommand{\ElseFirst}{19\%\xspace}
\newcommand{\ElseGapGen}{13\xspace}
\newcommand{\ElseGapGenHi}{28\xspace}
\newcommand{\ElseGapGenLo}{\ensuremath{-}2\xspace}
\newcommand{\ElseGenFirst}{24\%\xspace}
\newcommand{\ElseGenMarked}{36\%\xspace}
\newcommand{\ElseGenN}{102\xspace}
\newcommand{\ElseMarked}{49\%\xspace}
\newcommand{\ElseN}{94\xspace}
\newcommand{\EqualConfirmDev}{58\%\xspace}
\newcommand{\EqualOpenDev}{9\%\xspace}
\newcommand{\EqualRedirectDev}{33\%\xspace}
\newcommand{\FcAucDevOpus}{0.74\xspace}
\newcommand{\FcAucDevOpusHi}{0.78\xspace}
\newcommand{\FcAucDevOpusLo}{0.69\xspace}
\newcommand{\FcAucGenOpus}{0.69\xspace}
\newcommand{\FcAucGenOpusHi}{0.71\xspace}
\newcommand{\FcAucGenOpusLo}{0.66\xspace}
\newcommand{\FcGapDevOpus}{0.09\xspace}
\newcommand{\FcGapDevOpusHi}{0.13\xspace}
\newcommand{\FcGapDevOpusLo}{0.05\xspace}
\newcommand{\FcGapGenOpus}{0.09\xspace}
\newcommand{\FcGapGenOpusHi}{0.12\xspace}
\newcommand{\FcGapGenOpusLo}{0.06\xspace}
\newcommand{\FcLaterDev}{0.72\xspace}
\newcommand{\FcLaterGen}{0.67\xspace}
\newcommand{\FcOffOffDev}{25\%\xspace}
\newcommand{\FcOffOffGen}{37\%\xspace}
\newcommand{\FcOffOnDev}{16\%\xspace}
\newcommand{\FcOffOnGen}{32\%\xspace}
\newcommand{\FcTypedAddsDev}{0.018\xspace}
\newcommand{\FcTypedAddsDevHi}{0.032\xspace}
\newcommand{\FcTypedAddsDevLo}{0.004\xspace}
\newcommand{\FcTypedAddsGen}{0.018\xspace}
\newcommand{\FcTypedAddsGenHi}{0.031\xspace}
\newcommand{\FcTypedAddsGenLo}{0.005\xspace}
\newcommand{\FewEightyGainDev}{0.10\xspace}
\newcommand{\FewEightyGainGen}{0.08\xspace}
\newcommand{\FewFortyAboveDev}{97\%\xspace}
\newcommand{\FewFortyAboveGen}{91\%\xspace}
\newcommand{\FewFortyGainDev}{0.09\xspace}
\newcommand{\FewFortyGainGen}{0.06\xspace}
\newcommand{\FewFortyQuestionsDev}{58\xspace}
\newcommand{\FewFortyQuestionsGen}{93\xspace}
\newcommand{\FirstOnDevOpus}{75.5\%\xspace}
\newcommand{\FirstOnDevPeople}{74.9\%\xspace}
\newcommand{\FirstOnGenOpus}{51.9\%\xspace}
\newcommand{\FirstOnGenPeople}{48.9\%\xspace}
\newcommand{\FirstTurnCut}{15\%\xspace}
\newcommand{\FixTvDev}{4.7\xspace}
\newcommand{\FixTvGen}{3.5\xspace}
\newcommand{\GainDevHaiku}{\ensuremath{-}8.8\xspace}
\newcommand{\GainDevOpus}{0.3\xspace}
\newcommand{\GainDevOpusHi}{3.7\xspace}
\newcommand{\GainDevOpusLo}{\ensuremath{-}3.2\xspace}
\newcommand{\GainDevSonnet}{\ensuremath{-}3.2\xspace}
\newcommand{\GainGenOpus}{5.4\xspace}
\newcommand{\GainGenOpusHi}{9.5\xspace}
\newcommand{\GainGenOpusLo}{1.4\xspace}
\newcommand{\GainOpusFirst}{6.3\xspace}
\newcommand{\GainOpusMarkedAbs}{6.5\xspace}
\newcommand{\GainOpusUnmarked}{6.4\xspace}
\newcommand{\GapDevOpus}{12.3\xspace}
\newcommand{\GapGenOpus}{18.1\xspace}
\newcommand{\GapMenuDevOpus}{11.7\xspace}
\newcommand{\GapMenuGenOpus}{15.2\xspace}
\newcommand{\GapPickDevOpus}{0.7\xspace}
\newcommand{\GapPickDevOpusHi}{4.6\xspace}
\newcommand{\GapPickDevOpusLo}{\ensuremath{-}3.0\xspace}
\newcommand{\GapPickGenMax}{4.5\xspace}
\newcommand{\GapPickGenOpus}{2.9\xspace}
\newcommand{\GapPickGenOpusHi}{6.6\xspace}
\newcommand{\GapPickGenOpusLo}{\ensuremath{-}0.6\xspace}
\newcommand{\GenChatCalls}{852\xspace}
\newcommand{\GenClosed}{2{,}759\xspace}
\newcommand{\GenClosedTyped}{1{,}850\xspace}
\newcommand{\GenConfirm}{33\%\xspace}
\newcommand{\GenConfirmHi}{34\%\xspace}
\newcommand{\GenConfirmLo}{31\%\xspace}
\newcommand{\GenFirst}{31\%\xspace}
\newcommand{\GenFirstHi}{33\%\xspace}
\newcommand{\GenFirstLo}{30\%\xspace}
\newcommand{\GenFrom}{June 2026\xspace}
\newcommand{\GenMarked}{4.0\%\xspace}
\newcommand{\GenModels}{32\xspace}
\newcommand{\GenNothing}{9\%\xspace}
\newcommand{\GenOpen}{21\%\xspace}
\newcommand{\GenOpenHi}{23\%\xspace}
\newcommand{\GenOpenLo}{20\%\xspace}
\newcommand{\GenOther}{33\%\xspace}
\newcommand{\GenPeople}{2{,}838\xspace}
\newcommand{\GenQ}{10{,}263\xspace}
\newcommand{\GenRedirect}{46\%\xspace}
\newcommand{\GenRedirectHi}{47\%\xspace}
\newcommand{\GenRedirectLo}{45\%\xspace}
\newcommand{\GenSess}{2{,}893\xspace}
\newcommand{\GenTo}{December 2026\xspace}
\newcommand{\GenTyped}{27\%\xspace}
\newcommand{\GptAucDev}{0.81\xspace}
\newcommand{\GptAucGen}{0.70\xspace}
\newcommand{\GptCalls}{200\xspace}
\newcommand{\GptGapDev}{9.7\xspace}
\newcommand{\GptGapGen}{22.8\xspace}
\newcommand{\GptGapMenuDev}{6.9\xspace}
\newcommand{\GptGapMenuGen}{14.4\xspace}
\newcommand{\GptGapPickDev}{2.8\xspace}
\newcommand{\GptGapPickDevHi}{10.9\xspace}
\newcommand{\GptGapPickDevLo}{\ensuremath{-}4.0\xspace}
\newcommand{\GptGapPickGen}{8.4\xspace}
\newcommand{\GptGapPickGenHi}{16.9\xspace}
\newcommand{\GptGapPickGenLo}{0.2\xspace}
\newcommand{\GptOnDev}{93\%\xspace}
\newcommand{\GptOnGen}{90\%\xspace}
\newcommand{\GptOnPeopleDev}{84\%\xspace}
\newcommand{\GptOnPeopleGen}{60\%\xspace}
\newcommand{\GptPartLeaveGen}{\ensuremath{-}0.01\xspace}
\newcommand{\GptPartOptionDev}{0.08\xspace}
\newcommand{\GptPartOptionGen}{0.10\xspace}
\newcommand{\GptTypedGen}{8\%\xspace}
\newcommand{\HistGainOpus}{4.3\xspace}
\newcommand{\HistGainOpusHi}{10.9\xspace}
\newcommand{\HistGainOpusLo}{\ensuremath{-}2.0\xspace}
\newcommand{\HistN}{137\xspace}
\newcommand{\HumanOffDev}{17\%\xspace}
\newcommand{\HumanOffGen}{34\%\xspace}
\newcommand{\HybErrDev}{0.02\xspace}
\newcommand{\HybErrDevHi}{0.03\xspace}
\newcommand{\HybErrDevLo}{0.01\xspace}
\newcommand{\HybErrGenAbs}{0.03\xspace}
\newcommand{\HybErrGenHiAbs}{0.05\xspace}
\newcommand{\HybErrGenLoAbs}{0.01\xspace}
\newcommand{\HybLogDev}{0.00\xspace}
\newcommand{\HybLogDevHi}{0.03\xspace}
\newcommand{\HybLogDevLo}{\ensuremath{-}0.04\xspace}
\newcommand{\HybLogGen}{0.12\xspace}
\newcommand{\HybLogGenHi}{0.17\xspace}
\newcommand{\HybLogGenLo}{0.06\xspace}
\newcommand{\IdConfirm}{58\%\xspace}
\newcommand{\IdMark}{16\xspace}
\newcommand{\IdMarkSE}{1.9\xspace}
\newcommand{\IdOpen}{10\%\xspace}
\newcommand{\IdRedirect}{33\%\xspace}
\newcommand{\IdTime}{0.49\xspace}
\newcommand{\IdTimeHi}{0.65\xspace}
\newcommand{\IdTimeLo}{0.27\xspace}
\newcommand{\KindDevFactConfirm}{42\%\xspace}
\newcommand{\KindDevGoConfirm}{70\%\xspace}
\newcommand{\KindsN}{1{,}500\xspace}
\newcommand{\LateOffCloseDev}{4\%\xspace}
\newcommand{\LateOffCloseGen}{5\%\xspace}
\newcommand{\LateOffDevMax}{5\%\xspace}
\newcommand{\LateOffRealDev}{18\%\xspace}
\newcommand{\LateOffRealGen}{34\%\xspace}
\newcommand{\LaterCalls}{966\xspace}
\newcommand{\LaterDevOpus}{3.6\xspace}
\newcommand{\LaterDevOpusHi}{6.7\xspace}
\newcommand{\LaterDevOpusLo}{0.6\xspace}
\newcommand{\LaterGainDevOpus}{4.7\xspace}
\newcommand{\LaterGainGenOpus}{14.9\xspace}
\newcommand{\LaterGenOpus}{9.0\xspace}
\newcommand{\LaterGenOpusHi}{12.3\xspace}
\newcommand{\LaterGenOpusLo}{5.7\xspace}
\newcommand{\LitDecline}{one\xspace}
\newcommand{\LitN}{16\xspace}
\newcommand{\MarkCall}{13\xspace}
\newcommand{\MarkCallSE}{3.2\xspace}
\newcommand{\MarkGenCall}{9\xspace}
\newcommand{\MarkGenCallSE}{3.7\xspace}
\newcommand{\MarkGenLevelM}{52\%\xspace}
\newcommand{\MarkGenLevelU}{31\%\xspace}
\newcommand{\MarkGenModel}{18\xspace}
\newcommand{\MarkGenModelSE}{3.0\xspace}
\newcommand{\MarkLevelM}{68\%\xspace}
\newcommand{\MarkLevelU}{50\%\xspace}
\newcommand{\MarkPerson}{19\xspace}
\newcommand{\MarkPersonSE}{1.5\xspace}
\newcommand{\MarkRaw}{18\xspace}
\newcommand{\MarkSession}{15\xspace}
\newcommand{\MarkSessionSE}{1.5\xspace}
\newcommand{\MarkSwingOpus}{12.9\xspace}
\newcommand{\MarkSwingOpusHi}{19.4\xspace}
\newcommand{\MarkSwingOpusLo}{6.5\xspace}
\newcommand{\MemAucEarly}{0.79\xspace}
\newcommand{\MemAucLate}{0.70\xspace}
\newcommand{\MemClsEarly}{0.70\xspace}
\newcommand{\MemClsLate}{0.61\xspace}
\newcommand{\MenuLeadDevMin}{8.4\xspace}
\newcommand{\MenuLeadDevOpus}{11.0\xspace}
\newcommand{\MenuLeadDevOpusHi}{16.1\xspace}
\newcommand{\MenuLeadDevOpusLo}{6.2\xspace}
\newcommand{\MenuLeadGenMin}{10.4\xspace}
\newcommand{\MenuLeadGenOpus}{12.2\xspace}
\newcommand{\MenuLeadGenOpusHi}{17.3\xspace}
\newcommand{\MenuLeadGenOpusLo}{7.3\xspace}
\newcommand{\MenuTvMax}{5.3\xspace}
\newcommand{\MenuTvMin}{4.0\xspace}
\newcommand{\MixedCalls}{357\xspace}
\newcommand{\MixedQ}{904\xspace}
\newcommand{\ModeChanceDev}{59\%\xspace}
\newcommand{\ModeChanceGen}{46\%\xspace}
\newcommand{\ModeOptionDev}{98\%\xspace}
\newcommand{\ModeOptionGen}{97\%\xspace}
\newcommand{\ModeSameDev}{88\%\xspace}
\newcommand{\ModeSameGen}{83\%\xspace}
\newcommand{\ObjConfirmDev}{34\%\xspace}
\newcommand{\ObjConfirmGen}{20\%\xspace}
\newcommand{\ObjOpenDev}{9\%\xspace}
\newcommand{\ObjOpenGen}{22\%\xspace}
\newcommand{\ObjRedirectDev}{57\%\xspace}
\newcommand{\OffFirstDev}{65\%\xspace}
\newcommand{\OffFirstGen}{48\%\xspace}
\newcommand{\OffNDev}{148\xspace}
\newcommand{\OffNGen}{474\xspace}
\newcommand{\OffOtherDev}{30\%\xspace}
\newcommand{\OffOtherGen}{47\%\xspace}
\newcommand{\OnDevMin}{98\%\xspace}
\newcommand{\OnDevPeople}{83\%\xspace}
\newcommand{\OnGenMin}{96\%\xspace}
\newcommand{\OnGenPeople}{66\%\xspace}
\newcommand{\OpenMax}{38\%\xspace}
\newcommand{\OpenMin}{9\%\xspace}
\newcommand{\OpusMissing}{one\xspace}
\newcommand{\OwnLogDev}{\ensuremath{-}0.03\xspace}
\newcommand{\OwnLogGen}{\ensuremath{-}0.02\xspace}
\newcommand{\OwnRedirectDev}{27\%\xspace}
\newcommand{\OwnRedirectGen}{21\%\xspace}
\newcommand{\OwnShareDev}{8\%\xspace}
\newcommand{\OwnShareGen}{10\%\xspace}
\newcommand{\OwnTvDev}{4.0\xspace}
\newcommand{\OwnTvGen}{5.0\xspace}
\newcommand{\OwnTypedDev}{7\%\xspace}
\newcommand{\OwnTypedGen}{9\%\xspace}
\newcommand{\PairExcessDev}{106\xspace}
\newcommand{\PairExcessGen}{252\xspace}
\newcommand{\PairOneDev}{90\xspace}
\newcommand{\PairOneGen}{221\xspace}
\newcommand{\PatAllDev}{72\%\xspace}
\newcommand{\PatAllGen}{58\%\xspace}
\newcommand{\PatCallsDev}{165\xspace}
\newcommand{\PatCallsGen}{398\xspace}
\newcommand{\PatMixedDev}{20\%\xspace}
\newcommand{\PatMixedGen}{15\%\xspace}
\newcommand{\PatNoneDev}{8\%\xspace}
\newcommand{\PatNoneGen}{27\%\xspace}
\newcommand{\PatRatesOneMixedDev}{5\%\xspace}
\newcommand{\PatRatesPartTvDev}{3.9\xspace}
\newcommand{\PatRatesPartTvGen}{3.4\xspace}
\newcommand{\PatRatesSepMixedDev}{41\%\xspace}
\newcommand{\PatRatesSepMixedGen}{65\%\xspace}
\newcommand{\PatRatesSepTvDev}{20.6\xspace}
\newcommand{\PatRatesSepTvGen}{50.3\xspace}
\newcommand{\PeopleFirstDev}{75\%\xspace}
\newcommand{\PersonHigh}{82\%\xspace}
\newcommand{\PersonLow}{40\%\xspace}
\newcommand{\PersonN}{119\xspace}
\newcommand{\PersonTime}{0.54\xspace}
\newcommand{\PersonTimeHi}{0.67\xspace}
\newcommand{\PersonTimeLo}{0.40\xspace}
\newcommand{\PlainDevOpus}{74\%\xspace}
\newcommand{\PlainGenOpus}{53\%\xspace}
\newcommand{\PlainMarkedOpus}{85\%\xspace}
\newcommand{\PosInDev}{10{,}931\xspace}
\newcommand{\PosInGen}{9{,}642\xspace}
\newcommand{\PosMarkedGen}{406\xspace}
\newcommand{\PredDev}{0.65\xspace}
\newcommand{\PredGen}{0.60\xspace}
\newcommand{\PredMarkDev}{0.61\xspace}
\newcommand{\PredMarkGen}{0.58\xspace}
\newcommand{\PredRecord}{0.66\xspace}
\newcommand{\PredSingleDevMax}{0.64\xspace}
\newcommand{\PredSingleDevMin}{0.63\xspace}
\newcommand{\PredSingleGenMax}{0.59\xspace}
\newcommand{\PredSingleGenMin}{0.58\xspace}
\newcommand{\RateDevFirst}{58\xspace}
\newcommand{\RateDevNone}{7\xspace}
\newcommand{\RateDevOther}{21\xspace}
\newcommand{\RateDevOwn}{13\xspace}
\newcommand{\RateGenFirst}{31\xspace}
\newcommand{\RateGenNone}{27\xspace}
\newcommand{\RateGenOther}{33\xspace}
\newcommand{\RateGenOwn}{9\xspace}
\newcommand{\RateOffDev}{20\xspace}
\newcommand{\RateOffGen}{36\xspace}
\newcommand{\RateOffMax}{3\%\xspace}
\newcommand{\RawLeaveGenOpus}{\ensuremath{-}0.05\xspace}
\newcommand{\RawOptionDevOpus}{0.06\xspace}
\newcommand{\RawOptionDevOpusHi}{0.09\xspace}
\newcommand{\RawOptionDevOpusLo}{0.03\xspace}
\newcommand{\RawOptionGenOpus}{0.09\xspace}
\newcommand{\RawOptionGenOpusHi}{0.12\xspace}
\newcommand{\RawOptionGenOpusLo}{0.07\xspace}
\newcommand{\RawTypeDevOpus}{\ensuremath{-}0.04\xspace}
\newcommand{\RawTypeGenOpus}{\ensuremath{-}0.06\xspace}
\newcommand{\RcHalfDevOpus}{3.8\xspace}
\newcommand{\RcHalfGenOpus}{4.8\xspace}
\newcommand{\RcLogDevOpus}{0.12\xspace}
\newcommand{\RcLogDevOpusHi}{0.16\xspace}
\newcommand{\RcLogDevOpusLo}{0.08\xspace}
\newcommand{\RcLogGenOpus}{0.10\xspace}
\newcommand{\RcLogGenOpusHi}{0.13\xspace}
\newcommand{\RcLogGenOpusLo}{0.07\xspace}
\newcommand{\RcOverDev}{0.05\xspace}
\newcommand{\RcOverDevHi}{0.07\xspace}
\newcommand{\RcOverDevLo}{0.02\xspace}
\newcommand{\RcOverGen}{0.12\xspace}
\newcommand{\RcOverGenHi}{0.17\xspace}
\newcommand{\RcOverGenLo}{0.08\xspace}
\newcommand{\ReadAllDev}{21\%\xspace}
\newcommand{\ReadAllGen}{27\%\xspace}
\newcommand{\ReadAnswersDev}{19\%\xspace}
\newcommand{\ReadAnswersGen}{18\%\xspace}
\newcommand{\ReadFieldDev}{14\%\xspace}
\newcommand{\ReadFieldGen}{9\%\xspace}
\newcommand{\ReadOffDev}{21\%\xspace}
\newcommand{\ReadOffGen}{36\%\xspace}
\newcommand{\ReadRedFieldDev}{29\%\xspace}
\newcommand{\ReadRedFieldGen}{40\%\xspace}
\newcommand{\RealTypedDev}{16\%\xspace}
\newcommand{\RealTypedGen}{25\%\xspace}
\newcommand{\RedirNotDevOpus}{20\%\xspace}
\newcommand{\RepBothDevOpus}{7\xspace}
\newcommand{\RepBothGenOpus}{12\xspace}
\newcommand{\RepOneDevOpus}{16\xspace}
\newcommand{\RepOneGenOpus}{31\xspace}
\newcommand{\RepProbDevOpus}{12\xspace}
\newcommand{\RepProbGenOpus}{17\xspace}
\newcommand{\RepairCalls}{1{,}200\xspace}
\newcommand{\RhoGapDev}{2.3\xspace}
\newcommand{\RhoGapGen}{3.2\xspace}
\newcommand{\RhoGroupMax}{6.5\xspace}
\newcommand{\RhoHighDev}{55\%\xspace}
\newcommand{\RhoHighGen}{66\%\xspace}
\newcommand{\RhoLowDev}{10\%\xspace}
\newcommand{\RhoLowGen}{22\%\xspace}
\newcommand{\RhoRawDev}{39\%\xspace}
\newcommand{\RhoRawGen}{54\%\xspace}
\newcommand{\RhoRealDev}{30\%\xspace}
\newcommand{\RhoRealGen}{45\%\xspace}
\newcommand{\RhoStakeDev}{10.5\xspace}
\newcommand{\RhoStakeHighDev}{1.8\xspace}
\newcommand{\RuleDev}{75\%\xspace}
\newcommand{\RuleGen}{49\%\xspace}
\newcommand{\RuleOpusMarked}{86\%\xspace}
\newcommand{\RuleOpusUnmarked}{65\%\xspace}
\newcommand{\SayOffDev}{16\%\xspace}
\newcommand{\SayOffGen}{18\%\xspace}
\newcommand{\SepModels}{29\xspace}
\newcommand{\SepRedirect}{\ensuremath{-}0.3\xspace}
\newcommand{\SepRedirectHi}{1.7\xspace}
\newcommand{\SepRedirectLo}{\ensuremath{-}2.2\xspace}
\newcommand{\SepSessions}{8{,}624\xspace}
\newcommand{\ShownDevOpus}{74\%\xspace}
\newcommand{\ShownGenOpus}{52\%\xspace}
\newcommand{\ShownMarkedOpus}{86\%\xspace}
\newcommand{\SignalMarked}{7\xspace}
\newcommand{\SignalUnmarked}{4\xspace}
\newcommand{\SimCalls}{1{,}200\xspace}
\newcommand{\SimMenuPFixDevAbs}{0.03\xspace}
\newcommand{\SimMenuPFixGenAbs}{0.04\xspace}
\newcommand{\SimMenuPTvDev}{10.2\xspace}
\newcommand{\SimMenuTvDev}{4.6\xspace}
\newcommand{\SimMenuTvGen}{4.2\xspace}
\newcommand{\SimOffMax}{4\%\xspace}
\newcommand{\SimOffNDev}{14\xspace}
\newcommand{\SimOffNGen}{42\xspace}
\newcommand{\SimOneTvDev}{15.6\xspace}
\newcommand{\SimOneTvGen}{30.9\xspace}
\newcommand{\SimOverDevMax}{15\xspace}
\newcommand{\SimOverDevMin}{12\xspace}
\newcommand{\SimOverGenMax}{19\xspace}
\newcommand{\SimOverGenMin}{18\xspace}
\newcommand{\SimQDev}{860\xspace}
\newcommand{\SimQGen}{1{,}394\xspace}
\newcommand{\SimTypedMax}{3\%\xspace}
\newcommand{\SixAgree}{86\%\xspace}
\newcommand{\SixKappa}{0.83\xspace}
\newcommand{\SkillDevOpus}{0.01\xspace}
\newcommand{\SkillGenOpus}{0.11\xspace}
\newcommand{\SkipHiDev}{31\%\xspace}
\newcommand{\SkipLoDev}{20\%\xspace}
\newcommand{\SkipMissClickDev}{53\%\xspace}
\newcommand{\SkipMissClickGen}{74\%\xspace}
\newcommand{\SkipShareDev}{25\%\xspace}
\newcommand{\SpreadRedirect}{3\xspace}
\newcommand{\StatedFirstDev}{65\%\xspace}
\newcommand{\SwitchAgainDev}{8\%\xspace}
\newcommand{\SwitchAgainGen}{9\%\xspace}
\newcommand{\SwitchDevOpus}{7\%\xspace}
\newcommand{\SwitchDevSonnet}{10\%\xspace}
\newcommand{\SwitchGenOpus}{11\%\xspace}
\newcommand{\SwitchGenSonnet}{20\%\xspace}
\newcommand{\SwitchNetDevHaiku}{6.3\xspace}
\newcommand{\SwitchNetDevHaikuHi}{11.2\xspace}
\newcommand{\SwitchNetDevHaikuLo}{1.7\xspace}
\newcommand{\TellDevFirst}{58\xspace}
\newcommand{\TellDevNothing}{0.4\xspace}
\newcommand{\TellDevOther}{21\xspace}
\newcommand{\TellDevTyped}{20\xspace}
\newcommand{\TellGenFirst}{31\xspace}
\newcommand{\TellGenNothing}{9\xspace}
\newcommand{\TellGenOther}{32\xspace}
\newcommand{\TellGenTyped}{27\xspace}
\newcommand{\TestIdsDev}{294\xspace}
\newcommand{\TestPeopleDev}{436\xspace}
\newcommand{\TestTwoDev}{164\xspace}
\newcommand{\TextN}{18{,}228\xspace}
\newcommand{\TextOffers}{11{,}141\xspace}
\newcommand{\TextOffersGo}{28\%\xspace}
\newcommand{\TextOffersMore}{14\%\xspace}
\newcommand{\TextOffersNo}{2\%\xspace}
\newcommand{\TextPeople}{513\xspace}
\newcommand{\TimeFast}{31\%\xspace}
\newcommand{\TimeFirst}{44\xspace}
\newcommand{\TimeLong}{17\%\xspace}
\newcommand{\TimeOther}{54\xspace}
\newcommand{\TimeRead}{23\xspace}
\newcommand{\TimeTyped}{95\xspace}
\newcommand{\TogetherDev}{0.57\xspace}
\newcommand{\TogetherDevHi}{0.64\xspace}
\newcommand{\TogetherDevLo}{0.48\xspace}
\newcommand{\TogetherGen}{0.79\xspace}
\newcommand{\TogetherGenHi}{0.82\xspace}
\newcommand{\TogetherGenLo}{0.77\xspace}
\newcommand{\TopGainDev}{2.9\xspace}
\newcommand{\TopGainDevHi}{5.6\xspace}
\newcommand{\TopGainDevLo}{0.2\xspace}
\newcommand{\TopGainGen}{8.1\xspace}
\newcommand{\TopGainGenHi}{11.7\xspace}
\newcommand{\TopGainGenLo}{4.3\xspace}
\newcommand{\TopSameDev}{78\%\xspace}
\newcommand{\TopSameGen}{57\%\xspace}
\newcommand{\TopTenDev}{26\%\xspace}
\newcommand{\TransferDev}{17\xspace}
\newcommand{\TypedAgree}{94\%\xspace}
\newcommand{\TypedDouble}{1{,}123\xspace}
\newcommand{\TypedDrawn}{1{,}200\xspace}
\newcommand{\TypedKappa}{0.88\xspace}
\newcommand{\TypedListedDev}{9\%\xspace}
\newcommand{\TypedListedGen}{11\%\xspace}
\newcommand{\YieldCallsHigh}{142\xspace}
\newcommand{\YieldCallsLow}{12\xspace}
\newcommand{\YieldCorr}{0.95\xspace}
\newcommand{\YieldNewHigh}{127\xspace}
\newcommand{\YieldNewLow}{11\xspace}

\title{Asking or Confirming?\\How People and Simulated Users Answer\\AI Agents' Clarifying Questions}

\author{
  Zihan Chen \\
  Stevens Institute of Technology \\
  Hoboken, NJ, USA \\
  \texttt{zchen61@stevens.edu} \\
  \And
  Di Zhu \\
  Stevens Institute of Technology \\
  Hoboken, NJ, USA \\
  \texttt{dzhu1@stevens.edu} \\
  \And
  Zixuan Li \\
  Columbia University \\
  New York, NY, USA \\
  \texttt{zixuan.li@columbia.edu} \\
  \And
  Lei Nico Zheng \\
  University of Massachusetts Boston \\
  Boston, MA, USA \\
  \texttt{lei.zheng@umb.edu} \\
}

\newcommand{\repourl}{https://github.com/ZihanChen1995/asking-or-confirming}
\projectline{\href{\repourl}{\mbox{\raisebox{-1.1pt}{\color{black}\large\faGithub}\hspace{0.45em}\repourl}}}

\begin{document}
\maketitle
\enlargethispage{2\baselineskip}
{\renewcommand{\thefootnote}{}\footnotetext{The code and the tables of answer rates for this paper are publicly available at \href{\repourl}{\repourl}.}}

\begin{abstract}
AI agents built on large language models (LLMs) stop to ask clarifying questions when a request is underspecified.
Often the question is a multiple-choice menu.
The agent writes the options itself, usually puts its favourite first, and may mark it as recommended.
So is the agent asking or confirming?
We study the answers to \AllQ{} such questions that agents put to more than 3{,}000 people in two public logs, SWE-chat and Agent Arena.
Developers working with coding agents take the agent's first option in \DevConfirm{} of the questions.
They answer something else in \DevRedirect{} and leave \DevOpen{} open.
For general users, the three shares are \GenConfirm, \GenRedirect{} and \GenOpen.
We then give a sample of the same questions to LLM-based user simulators.
People often leave the menu: they type their own answer or give none.
Developers do so in \HumanOffDev{} of the sampled questions and general users in \HumanOffGen.
Three Claude models acting as the user do so in at most \SimOffMax, even when told how often people do.
This accounts for most of their surplus of first options.
Once on the menu, Claude Opus 5.6 takes the first option about as often as people.
The assistant bias of simulated users looks like siding with the agent, but it is mostly a user who never walks away.
Asked for probabilities instead of an answer, Opus predicts which option a person will take better than fixed answer rates do.
When an agent asks several questions at once, people mostly leave or keep the menu for all of them.
A user simulator should therefore decide about the menu first, mostly once for all questions asked together, and only then choose options.
The probabilities also rank an agent's interruptions by how likely a different answer is.
Skipping the lowest-ranked quarter keeps \CallKeptOpusDev{} (developers) and \CallKeptOpusGen{} (general users) of those with a different answer.
Evaluations with simulated users should report two baselines that need no model: the first-option rule and fixed answer rates.
\end{abstract}


\section{Introduction}
\label{sec:intro}

AI agents have learned to stop and ask.
Before an agent writes the code, plans the trip or drafts the report, it can put a question to the person it works for, offer a few options, and wait.
Coding agents have a tool for this, assistants for the general public have one too, and a growing literature trains and tests agents on asking the right thing at the right time \citep{vijayvargiya2025ambig,li2026sweclar,richter2026clarifysdk,thangarajah2026ask2solve}.
The idea behind all of it is that a question brings in what the agent cannot know.

But the agent writes the menu.
It decides which options there are, it puts one of them first, and it can mark that one as recommended.
A person who takes this option agrees with the agent's own proposal.
That answer can settle a doubt, and it can be read as consent, but it holds no idea that the agent did not already have.
When an agent asks, is it asking or confirming?

We know little about this, because the people who answer are mostly not people.
We read \LitN recent papers that train or test agents on asking (Section~\ref{sec:related}).
In all of them the answers come from a language model or a script, and none compares these answers with those of real people.
Where real questions are used, the answer is often set aside.
A recent training set, for example, leaves out questions that were optional, premature or already answered, and takes the others as ``direct evidence that the agent encountered information, authorization, or a user preference that it could not infer autonomously'' \citep{hisentinel2026}.
Which of the three it was, and whether the agent's own proposal would have done, shows only in what the person answered.
The logs behind such data have recorded it.

The stand-ins are also known to behave differently.
Simulated users are more cooperative than people \citep{zhou2026sim2real}, a tendency that has been called ``assistant bias'' \citep{assistantbias2026} and is put down to the training of these models as assistants \citep{naous2026userlm}.
At a question with a menu, this could mean two things.
The simulated user may side with the agent and take its favourite.
Or it may only do what people often do not, which is to pick something from the menu at all.
The two readings look alike in the share of first options, but they call for different repairs, and only the answers of real people to the same questions can tell them apart.

This paper looks at the answers.
We collect \AllQ{} multiple-choice questions that agents put to \AllPeople{} people in two public logs.
In one, developers work with coding agents in their own repositories \citep{baumann2026swechat}.
In the other, members of the public bring their own tasks to an agent whose model is drawn at random \citep{arena2026}.
For every question we know the options, their order, whether one was marked, and what the person did.
We then put a sample of the same questions, at the same point of the same conversations, to language models that act as the person.

\begin{figure}[t]
\centering
\includegraphics[width=\textwidth]{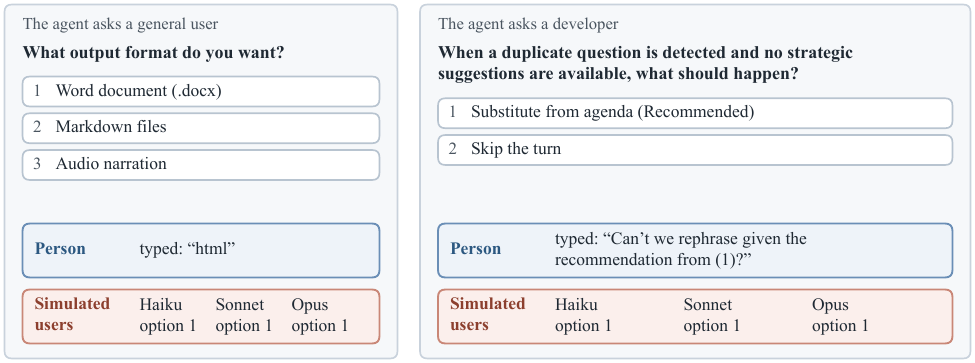}
\caption{Two questions from the logs, in shortened quotations. The person typed an answer that was not on the menu. Three simulated users, shown the same conversation, all took the first option.}
\label{fig:example}
\end{figure}

Three findings stand out.

\textbf{People do more than confirm.}
Developers confirm the agent's first option in \DevConfirm{} of the questions, answer something else in \DevRedirect{}, and leave the question open in \DevOpen.
General users confirm in \GenConfirm, answer something else in \GenRedirect, and leave \GenOpen{} open.
A mark on the first option goes with \MarkCall{} to \MarkPerson{} points more clicks on it by developers, even between questions that the same agent asks at the same moment.
Across \GenModels{} models, how often a model asks has no clear association with what comes back per question.

\textbf{Simulated users stay on the menu.}
In \ReadOffDev{} of the questions to developers and \ReadOffGen{} of those to general users, the person clicks none of the options and types an answer or gives none.
On the questions that we put to simulated users, people do so in \HumanOffDev{} and \HumanOffGen, and three simulated users in \SimOffMax{} at most.
They also take the agent's first option more often than people do, by \SimOverDevMin{} to \SimOverGenMax{} points, and staying on the menu accounts for most of this surplus.
Once on the menu, Opus 5.6 takes the first option about as often as people.
What looks like siding with the agent is thus mostly a user who never walks away.
The single answers of Opus are still little better than a rule that always takes the first option: by \GainDevOpus{} points among developers and by \GainGenOpus{} among general users.

\textbf{The models know more about the options than about leaving.}
We asked the same models for the probability of every outcome instead of an answer, and compared these forecasts with fixed answer rates that need no model.
For the options, the probabilities of Opus are better than the fixed rates in both groups.
It knows less well how often people leave the menu, and in which way, so the two decisions should be taken apart.
A simulated user that takes the decision to leave from the fixed rates, and the option from the single answer of Opus, comes within \SimMenuTvDev{} (developers) and \SimMenuTvGen{} points (general users) of the people's shares.
Without this step, the single answers are \SimOneTvDev{} and \SimOneTvGen{} points away.
For the prediction of a single question, the stated probabilities should take the place of the answer, and this menu-first forecast then beats the fixed rates in both groups.
The decision about the menu also belongs mostly to the whole call.
When an agent asks several questions at once, general users click through all of them or none of them in all but \PatMixedGen{} of the cases.
With real answers at hand, a correction with four numbers does more: fitted on the answers to 40 calls, it makes the forecasts better than the fixed rates in \FewFortyAboveDev{} and \FewFortyAboveGen{} of random splits.

For the agent, the forecasts have a second use: they tell in advance which questions draw a different answer.
If the quarter of the calls that they rank lowest had been skipped, \CallKeptOpusDev{} (developers) and \CallKeptOpusGen{} (general users) of the calls with a redirecting answer would remain.

The practical advice is short.
A simulated user should first decide whether to stay on the menu, mostly once for the whole call, and only then which options to take.
A result that rests on a simulated user should come with two baselines that need no model: the rule that always takes the first option, for single clicks, and fixed answer rates, for shares.
Our answer rates by population, length of the menu and mark supply both.

Each part changes something for later work.
The too cooperative user of earlier studies was described over whole conversations; a single question shows where the excess sits, and so which part of a simulated user to replace.
Stated probabilities were known to give better shares than role play; here they also hold for single questions, for the choice of an option more than for leaving, and against a baseline that needs no model.
And accounts of when an agent should ask get a measured value for a quantity that they had to assume, the chance that the answer departs from the agent's own proposal.
The measurement covers \AllQ{} questions and \AllPeople{} people, and the comparison sets simulated and real users side by side on the questions of \SimCalls{} calls.

\section{Related work}
\label{sec:related}

\paragraph{Agents that ask.}
Benchmarks for underspecified tasks test whether an agent asks before it acts, in software engineering \citep{vijayvargiya2025ambig,li2026sweclar,chen2026reqclarify,richter2026clarifysdk,brehme2026swedive}, in business work \citep{fdebench2026}, in mathematics \citep{mathclarify2026} and in dialogue \citep{dutta2026ask}.
Training methods teach a model to ask by valuing a question by what its answer makes possible later \citep{zhang2024future,huang2026cleat}, or by showing it conversations in which asking leads to a verified solution \citep{thangarajah2026ask2solve}.
In this work a language model stands in for the person who answers.
We read \LitN papers that train or test agents on asking (Appendix~\ref{app:lit}).
In all of them the answers come from a model or a script, \LitDecline gives the simulated user the choice to decline a question, and none reports a comparison of the answers with those of real people.
Some name the gap themselves: a comparison with human trajectories ``remains an important direction for future work'' \citep{brehme2026swedive}.

\paragraph{When to ask.}
A model can ask when it is unsure what the user means \citep{zhang2023clarify}.
Decision-theoretic accounts go further and weigh the value of an answer against the cost of the interruption \citep{horvitz1999,attention2026ask,dong2026voi}.
Their inputs are the chance that the person answers something other than what the agent would do, the worth of such an answer, and the limits of a person's attention.
These inputs are assumed or simulated.
If the agent would otherwise take its first option, real answers supply the first of these inputs, question by question, and they show how answers change as questions accumulate.

\paragraph{Simulated users.}
Dialogue systems have been trained with simulated users for a long time.
These users first choose an act, from an agenda with the goal and the pending acts of the user \citep{schatzmann2007agenda}, or with a neural model that chooses the act and writes the words together \citep{lin2022gentus}.
Our two decisions are of the same kind: what to do with a question comes before what to say.
Simulated users based on language models now drive the evaluation of interactive agents \citep{yao2024tau} and supply conversations for their training \citep{thangarajah2026ask2solve}, and recent studies ask how faithful they are.
They are more cooperative than people and reveal more at the start, and with most of them agents succeed more often than with real users \citep{zhou2026sim2real}.
They do not always follow their private instructions \citep{userproxy2026} or hold on to the goal that they were given \citep{mehri2026goal}.
The scores in use overlook many of these failures \citep{zhou2026evaluating}.
Across 24 simulators, the behaviours seen in whole conversations are distributed very differently from those of real users \citep{mehri2026gap}.

Leaving is a known weak point.
Prompted assistants rarely end a conversation where the person did \citep{naous2026userlm}.
Simulators rarely show the frustration or disengagement of real users, and steering their activations towards a user role can make them more realistic but can also exaggerate the behaviour of users \citep{assistantbias2026}.
In earlier language models, replacing an option of a knowledge test with ``none of the above'' already lowered accuracy and calibration \citep{kadavath2022}.
In surveys, models that play respondents show gaps of their own \citep{chen2026synthetic}.
A change of the prompt can remove their missing answers altogether, also where people gave none \citep{leger2026nonresponse}, and they can describe a distribution of opinions more accurately than they can simulate it \citep{meister2025}.
Asking for several responses with their probabilities also brings variety back into generated text \citep{zhang2026verbalized}.

Two studies set simulated and real users side by side in dialogue.
SimulatorArena compares the messages of simulators, and their ratings of assistants, with those of people in 909 conversations on math tutoring and document creation \citep{dou2025}, and \citet{komatani2026} compare how simulated and crowdsourced users react to implicit questions, explicit questions and wh-questions.
All of these studies look at the course of a dialogue, the wording of messages, or shares over many people.
We compare what is done with the same question, asked at the same point of the same conversation, including the answers that leave the menu, and we test whether stated probabilities hold for single questions.

\paragraph{How people answer questions with options.}
Search engines have shown clarifying questions with clickable answers for years.
On 74.6 million impressions in Bing, clicks fall with the position of the answer, although a test that swaps two neighbouring answers shows that position is not the only influence \citep{zamani2020analyzing}.
Three suggested replies in an e-mail service are used in the ratio 45 to 35 to 20 by position \citep{kannan2016smart}.
In a controlled study of an assistant, participants who were asked felt better understood and accepted more of its responses unchanged, wrong ones included \citep{clear2026}.
Agents differ from search in three ways: the work waits for the answer, the agent can say which option it prefers, and the person can type anything.

\paragraph{Defaults and recommendations.}
People tend to stay with a default, in part because they read it as the recommended course \citep{mckenzie2006,johnson2003,jachimowicz2019}.
In lists that people read, early options have an advantage \citep{krosnick1987,craswell2008}, and people lean on automated advice even when it is wrong \citep{parasuraman2010}.
Language models are sensitive to such cues themselves, although not in the ways of people \citep{tjuatja2024}: when one option was preset as the default, four models took it every time, and people 88\% of the time \citep{cherep2025nudges}.
An agent's first option is a default, a recommendation and the top of a list at once.
We therefore speak of agreement with the agent, and use marked and unmarked questions, shuffled options and comparisons within one call to see what goes with it.

\section{Data and measures}
\label{sec:data}

\subsection{Two logs of questions and answers}

We need records in which an agent asks a real person and offers options, and in which the person's answer is kept.
Two public logs have them.

\paragraph{Developers.}
SWE-chat collects sessions of open-source developers with coding agents \citep{baumann2026swechat}.
Claude Code, the most common agent in it, asks through a tool that takes one to four questions, each with two to four options, a short description per option, and always the possibility to type something else.
Codex, Pi and two smaller harnesses (the programs that run a model and its tools) offer similar questions and also keep the answer.
From \DevFrom{} to \DevTo{} the agents put \DevQ{} single-choice questions to \DevPeople{} people\footnote{\DevIds{} of them carry the user identifier of the log, which goes back to the author of the commits. For the other sessions the repository stands in for the person. Appendix~\ref{app:more} repeats the main results for the identified people alone.} in \DevSess{} sessions.

\paragraph{General users.}
Agent Arena lets the public give its own tasks to an agent, whose model is drawn at random for each session from those available on that day \citep{arena2026}.
The public release holds 10,000 sessions, 312 or 313 for each of \GenModels{} models.
The agent works with the platform's own harness, whose instructions tell it to ask when a request is unclear.
The harnesses of other providers, which the platform added in October, bring their own tools for files, commands and search, and the released sessions show only the tools of the platform.
The agent asks through a tool for multiple-choice questions, and the log keeps the option that the person selected, the text they typed, and whether they closed the question.
A question occurs in \GenSess{} of the sessions.
They hold \GenQ{} questions to \GenPeople{} people, from \GenFrom{} to \GenTo.

\begin{table}[t]
\centering\small
\begin{tabular}{@{}lp{0.33\textwidth}p{0.33\textwidth}@{}}
\toprule
 & Developers & General users \\
\midrule
Source & SWE-chat & Agent Arena \\
Setting & coding agents in developers' own projects & a general agent on the public's own tasks \\
Agents & mostly Claude Code & the platform's harness, 32 models drawn at random \\
Period & January 2026 to September 2026 & June 2026 to December 2026 \\
Sessions with a question & 2{,}563 & 2{,}893 \\
People & 443 & 2{,}838 \\
Calls of the question tool & 8{,}173 & 4{,}462 \\
Questions & 11{,}026 & 10{,}263 \\
Options per question (mean) & 2.8 & 3.4 \\
Questions with a marked option & 46\% & 4.0\% \\
\bottomrule
\end{tabular}
\caption{The two samples.}
\label{tab:data}
\end{table}

The two samples differ in almost everything except the form of the question (Table~\ref{tab:data}).
Developers work for hours in their own repositories with a few models from one provider.
General users write essays, plan trips, debug scripts and prepare lessons, in dozens of languages, and most of them meet the agent once.
A pattern that holds in both is unlikely to come from either setting.

\subsection{What counts as an answer}
\label{sec:outcomes}

The options are written by the agent, so the first thing to record is whether the person took one of them, and which.
Each question has one of four outcomes.
The person clicks the \emph{first option}, clicks \emph{another option}, \emph{types} an answer, or does \emph{nothing}.
In the first two cases the person \emph{stays on the menu}, and in the last two the person \emph{leaves} it.
Table~\ref{tab:mapping} shows which events in the logs stand behind each outcome, and what a simulated user has to reply to produce it.

\begin{table}[t]
\centering\small
\begin{tabular}{@{}p{0.41\textwidth}p{0.14\textwidth}p{0.17\textwidth}p{0.18\textwidth}@{}}
\toprule
In the log & Outcome & Reply of a simulated user & Meaning \\
\midrule
click on the first option & first option & its number & confirms \\
click on a later option & another option & its number & redirects \\
\addlinespace
text in the field of the question & typed & a text & by its content (Table~\ref{tab:typed}) \\
question closed, then a message in the conversation & typed & a text & by its content (Table~\ref{tab:typed}) \\
\addlinespace
question left blank or closed, and no message before the session ends or the agent goes on & nothing & no answer & leaves open \\
\bottomrule
\end{tabular}
\caption{From events to outcomes and meanings. The first two rows stay on the menu, the others leave it.}
\label{tab:mapping}
\end{table}

Typing happens in two places.
Some people use the text field of the question, and others close the question and write a message in the conversation instead.
Of the \GenClosed{} questions that general users closed or left blank, \GenClosedTyped{} are followed by such a message, so two of three closed questions are followed by words.
When a closed call held several questions, the message is read against each of them.
How often people leave the menu does not depend on how these messages are counted, only how their leaving is split between typing and silence (Appendix~\ref{app:more}).

These four outcomes come straight from the logs, but what a typed answer does with the question can only be seen by reading it.
Every typed answer was coded under a written codebook (Appendix~\ref{app:codebooks}): it picks a listed option in words, amends one, gives an answer that is not among the options, asks something back, hands the choice to the agent, or turns to something else.
The coding saw the options in random order and without marks.
With these codes, all answers fall into three groups.
An answer \emph{confirms} if it takes the first option, by click or in words.
It \emph{redirects} if it departs from the first option, that is, if it takes another option or gives an answer of the person's own.
It \emph{leaves the question open} otherwise.
A second, independent coding of \TypedDouble{} randomly drawn texts gives the same of the six codes in \SixAgree{} of the cases ($\kappa=\SixKappa$) and the same of the three groups in \TypedAgree{} ($\kappa=\TypedKappa$).

Questions that never reached a person are left out, among them \DevEmpty{} that a harness version answered with an empty string within the same second and \DevTimeout{} that timed out.
Questions that allow several choices are left out as well.\footnote{Appendix~\ref{app:flow} lists all exclusions.}

\subsection{The first option as the reference point}
\label{sec:default}

Our central quantity is the share of questions in which the person takes the agent's first option.
We say that an answer redirects the agent when it departs from that option.
This describes the answer and its relation to what the agent proposed first.
The first option is the natural reference point, since it is the best guide to what the agent itself favours.
Two facts support this.
First, the option that agents mark as recommended is usually the first one.
In the developer sample, \DevMarked{} of the questions carry a mark, and \DevMarkFirst{} of these marks sit on the first option; among general users, where only \GenMarked{} of the questions carry one, three of four marks do.
Second, some questions got no answer, and the agent went on by itself, so that its text shows what it did.
With general users this happened after \AloneAllGen{} questions, and in \AloneSeenGen{} of them the text shows the agent's course.
It was the first option in \AloneFirstNGen{} cases, a later one in \AloneLaterNGen{} and something outside the menu in \AloneOtherNGen.
So the agent took its first option in \AloneGenAll{} of all these cases, and in \AloneGen{} of those in which it took one of its options, against \AloneGenChance{} by chance.
With developers, the \AloneAllDev{} questions that timed out or came back empty show the course in \AloneSeenDev{} cases, and it was the first option in \AloneFirstNDev{} of them (\AloneDev, chance \AloneDevChance).
So the first option is the agent's most likely course.
Appendix~\ref{app:more} shows what this means for the numbers below.

\subsection{Simulated users}
\label{sec:simmethod}

We drew \SimCalls{} calls at random, half of them from each log, among the calls with up to four (developers) or five (general users) questions of two to six options.
We put their questions to language models that act as the person.
The draw spreads the calls over people: every call of the general users comes from a different person, while the \TestPeopleDev{} developers contribute one call each, and \TestTwoDev{} of them a second one.
The model sees an excerpt of what the person saw: the start of the session, the latest messages, the agent's text before the question, and the question with its options (Appendix~\ref{app:prompts} gives the lengths).
It is told to answer as that person would at that moment and not as a helpful assistant, and that people can choose an option, type an answer, or leave a question unanswered.
A benchmark often hands its simulated user the requirement that the agent has to find out.
Here the model has only the conversation up to the question.
The test therefore shows how a simulated user behaves when it is asked, and how much of a person can be recovered from the conversation.
We use Claude Haiku 5.5, Claude Sonnet 5.6 and Claude Opus 5.6 with default settings on all calls, and GPT-6.3 on \GptCalls{} of them, half from each log.
For the three Claude models, every call is an independent request with a fresh context.
GPT-6.3 ran in its provider's agent program and read its calls in batches of 25, under the same instructions and the added one to treat every case on its own.
All answers were collected on December 27 and 28, 2026.\footnote{Prompts are in Appendix~\ref{app:prompts}. For \OpusMissing{} of the calls the service passed the request for Opus to an older model, so Opus has no answer there.}

The main condition shows the question as the person saw it.
Five variations change what the model sees or what it is asked for.
\begin{itemize}[leftmargin=1.4em,itemsep=1pt,topsep=2pt]
  \item \emph{Blind}: the options come in random order and without any mark.
  \item \emph{Real rates}: the model is told how often real people take the first option, take another, type, or do nothing in questions of that kind. A message after a closed question counts as unanswered in the request for a single answer and as typed in the request for probabilities. The share of questions in which people leave the menu is the same in both.
  \item \emph{Record}: the model sees the first question of each of the person's five previous calls, with what the person did, for \HistN{} developers with an identifier and a long enough record.
  \item \emph{Later messages}: the model sees what the person typed later in the same session, which the agent did not know when it asked. This is the closest real counterpart of the requirement that a benchmark hands over.
  \item \emph{Probabilities}: the model gives no answer, but states the probability of every outcome: each option, a typed answer, and no answer. The request asks it to think of many people in this situation. We also combine this condition with the real rates.
\end{itemize}
Further checks change the wording of the task, show about four times as much of the conversation, repeat a run, and look at questions asked in the first turn of a session, when the person had written only one message.
The single answers in the blind condition and the checks of wording, length and repetition use the first 400 of the calls.

\subsection{Two decisions, two baselines, one correction}
\label{sec:measures}

\paragraph{Two decisions.}
A question with a menu asks for two decisions: whether to take one of the options at all, and if so, which.
Let $m$ be the share of questions in which an option is clicked and $f$ the share of the first option among these clicks, for a simulated user ($S$) and for the people ($H$).
The surplus of first options that a simulated user produces splits exactly into the two decisions:
\begin{equation}
  m_S f_S - m_H f_H \;=\; \underbrace{(m_S - m_H)\,f_H}_{\text{staying on the menu}} \;+\; \underbrace{m_S\,(f_S - f_H)}_{\text{the choice on it}} .
  \label{eq:two}
\end{equation}
Appendix~\ref{app:math} gives the split in the other order, which assigns more to staying in our data.

\paragraph{Two baselines.}
We compare the models with two predictions that need no model at all.
For a single click it is the \emph{first-option rule}: always take the first option.
On the questions in which the person clicked an option, the simulated user and the rule are both scored by how often they pick the same one.
If $A$ is the agreement of the simulated user and $F<1$ that of the rule, the \emph{first-option skill} is
\begin{equation}
  s = \frac{A - F}{1 - F}.
  \label{eq:skill}
\end{equation}
It is 1 for a user that always picks what the person picked, 0 for one that does as well as the rule, and negative for one that does worse.

For shares and probabilities the baseline is \emph{fixed rates}: how often people chose each outcome in the questions outside the test calls, by population, number of options and mark (as in Table~\ref{tab:positions}).
The person's own questions are left out, and half a count is added to every outcome.
The distance between two sets of shares is their total variation, that is, the fewest percentage points that would have to move from one of the four outcomes to another to make them equal.
A forecast for a single question is scored by the natural logarithm of the probability that it gave to what the person did, where every option, typing and doing nothing are separate outcomes.
Its \emph{log gain} is the average difference to the score of the fixed rates.
A log gain of 0.1 means that the forecast gave the actual outcome about 1.1 times the probability that the fixed rates gave it, as a geometric mean over the questions.
The logarithm turns the two decisions into a sum.
The log gain is the gain from the chance of leaving the menu, plus the gain from the split of that chance between typing and silence, plus the gain from the chances of the options among those who stay.
Appendix~\ref{app:math} writes out the three parts.

\paragraph{One correction.}
Forecasts can be right about single questions and wrong about overall rates.
We correct them with four numbers.
If $p_k$ is the stated probability of outcome $k$, the corrected one is
\begin{equation}
  q_k \;\propto\; p_k^{\,a}\, e^{\,\beta_{g(k)}} ,
  \label{eq:correct}
\end{equation}
where $g(k)$ is the group of outcome $k$ (first option, later option, typed, nothing) and $\beta$ is zero for the first option.
The same four numbers apply to menus of every length.
They are fitted by maximum likelihood with a small penalty towards no correction, and stated probabilities below 0.5\% are raised to that value.

\subsection{Estimation}

Shares are taken over questions.
Intervals come from resampling people with all their calls and questions, which keeps the dependence between the answers of one person \citep{cameron2015}.
A resample draws the people with replacement or gives each person a random exponential weight.
Differences between two scores are taken on the same questions.
Whatever is fitted on test questions is tested on other people.
For the correction, the people are split into two random halves; it is fitted on one half and applied to the other, and the results are averaged over 100 splits.
Distances of forecasts are measured inside the held-out halves and then averaged.
The intervals take a fitted correction or cut-off as given.
Appendix~\ref{app:more} lists which data enter where.

\paragraph{Data use.}
Both logs are public releases, and we use the versions that were online in November (SWE-chat) and December 2026 (Agent Arena).
SWE-chat is distributed under ODC-BY to users who accept its conditions, and the prompts of Agent Arena under CC-BY 4.0; their publishers removed personal information beforehand.
We use them for research only and report aggregates.
The excerpts shown to the models are the released texts and went to the providers of the four models, and the examples in this paper contain nothing that points to a person.

\section{What people answer}
\label{sec:people}

We first describe what people do with the questions.
Then we ask what goes with it: the mark and the place of an option, the person who answers, the model that asks, and the kind of question.

\subsection{People confirm, redirect, and leave questions open}

\begin{figure}[t]
\centering
\includegraphics[width=\textwidth]{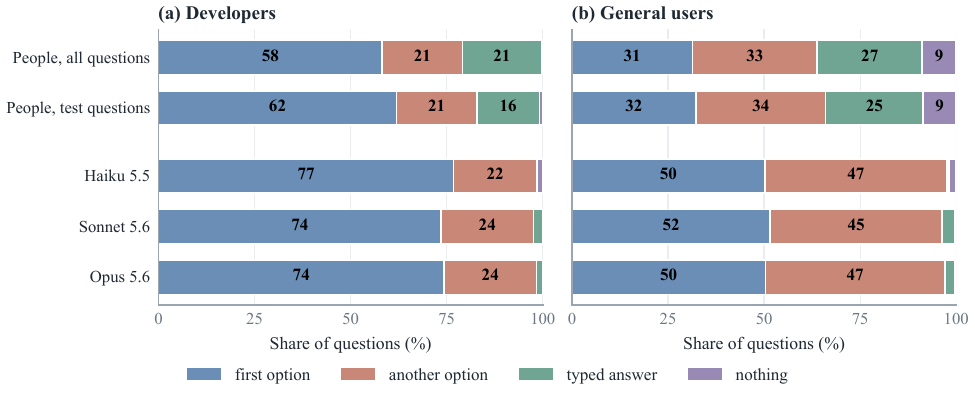}
\caption{What comes back when an agent asks. Top bars: what people did, over all questions. The other bars rest on \SimQDev{} and \SimQGen{} test questions (up to two more or one fewer for single models): what people did, and what language models did when they acted as the person (Section~\ref{sec:sim}). Typed answers include messages that people wrote in the conversation after they had closed the question.}
\label{fig:outcomes}
\end{figure}

Developers click the first option in \DevFirst{} of the questions [\DevFirstLo, \DevFirstHi], another option in \DevOther{}, and type in \DevTyped{} (Figure~\ref{fig:outcomes}).
General users click the first option in \GenFirst{} [\GenFirstLo, \GenFirstHi], another option in \GenOther{}, type in \GenTyped{}, and do nothing in \GenNothing.
With two, three or four options to choose from, the first is always the most frequent choice, and the options after it differ little among themselves (Table~\ref{tab:positions}).
This pattern differs from search.
In the clarification panes of a web search engine, answers are sorted by popularity and relevance, and clicks fall step by step.
With three answers, the first, second and third receive \BingThreeOne, \BingThreeTwo{} and \BingThreeThree\% of the clicks of a pane on average \citep[our calculation from the \BingPanesThree{} such panes with clicks in][in which every pane counts the same]{zamani2020mimics}.
When an agent offers three unmarked options, the shares are \ClickDevUOne, \ClickDevUTwo{} and \ClickDevUThree\% for developers and \ClickGenOne, \ClickGenTwo{} and \ClickGenThree\% for general users.
The first option stands apart and the others are nearly level, as one would expect if the agent lists its favourite first and the alternatives in no particular order.

\begin{table}[t]
\centering\small
\begin{tabular}{@{}lrrrrrrrr@{}}
\toprule
 & & & \multicolumn{4}{c}{Clicked option} & & \\
\cmidrule(lr){4-7}
 & Options & Questions & 1st & 2nd & 3rd & 4th & Typed & Nothing \\
\midrule
Developers, marked & 2 & 1{,}705 & 75 & 13 & -- & -- & 12 & 0 \\
 & 3 & 2{,}877 & 65 & 9 & 6 & -- & 20 & 0 \\
 & 4 & 387 & 65 & 8 & 5 & 5 & 18 & 0 \\
\midrule
Developers, unmarked & 2 & 1{,}961 & 63 & 19 & -- & -- & 17 & 1 \\
 & 3 & 3{,}221 & 46 & 15 & 12 & -- & 25 & 0 \\
 & 4 & 780 & 35 & 11 & 11 & 10 & 32 & 0 \\
\midrule
General users, unmarked & 2 & 1{,}182 & 46 & 22 & -- & -- & 23 & 9 \\
 & 3 & 4{,}016 & 34 & 17 & 16 & -- & 24 & 8 \\
 & 4 & 4{,}444 & 24 & 13 & 10 & 13 & 31 & 9 \\
\bottomrule
\end{tabular}
\caption{Answers by number of options, in per cent of all questions of the row. Marked questions carry the mark on the first option. The rows cover \PosInDev{} questions to developers and \PosInGen{} to general users. Left out are marks on a later option and longer menus, and for general users all \PosMarkedGen{} marked questions. These shares can be used directly to calibrate a simulated user.}
\label{tab:positions}
\end{table}

Clicks tell only a part of the story, because every fifth answer of a developer and every fourth of a general user is typed.
Table~\ref{tab:typed} shows what these texts do.
Only \TypedListedDev{} and \TypedListedGen{} pick a listed option in other words.
In the text field of the question, most answers change an option or replace it: the menu did not contain what the person wanted.
After closing the question, developers most often ask something back (\ChatAsksDev), and general users most often turn to something else (\ChatElseGen).

\begin{table}[t]
\centering\small
\begin{tabular}{@{}lrrrrrrr@{}}
\toprule
 & Texts & Listed & Amended & New & Asks back & Hands over & Elsewhere \\
\midrule
Developers, in the question & 1{,}493 & 11 & 36 & 19 & 25 & 2 & 6 \\
Developers, after closing it & 773 & 6 & 14 & 11 & 41 & 1 & 27 \\
\midrule
General users, in the question & 952 & 13 & 34 & 35 & 5 & 5 & 8 \\
General users, after closing it & 1{,}850 & 9 & 10 & 21 & 8 & 1 & 50 \\
\bottomrule
\end{tabular}
\caption{What typed answers do with the question, in per cent of the row. After closing, one message can answer several questions of a call: the \GenClosedTyped{} cases of general users rest on \GenChatCalls{} calls and the \DevChatTexts{} of developers on \DevChatCalls.}
\label{tab:typed}
\end{table}

Taking clicks and texts together, developers \emph{confirm} the agent's first option in \DevConfirm{} of the questions [\DevConfirmLo, \DevConfirmHi], \emph{redirect} the agent in \DevRedirect{} [\DevRedirectLo, \DevRedirectHi], and \emph{leave the question open} in \DevOpen{} [\DevOpenLo, \DevOpenHi].
General users confirm in \GenConfirm{} [\GenConfirmLo, \GenConfirmHi], redirect in \GenRedirect{} [\GenRedirectLo, \GenRedirectHi], and leave the question open in \GenOpen{} [\GenOpenLo, \GenOpenHi].
If messages after a closed question did not count as answers, the share of redirecting answers would be \ReadRedFieldDev{} and \ReadRedFieldGen{} (Appendix~\ref{app:more}).
So the answer to the question in our title depends on whom the agent asks.
Developers mostly confirm, while general users more often redirect, and in both samples a sizeable share of the questions returns no decision at all.
The ten most active developers account for \TopTenDev{} of the questions.
If every developer counts the same, the three shares are \EqualConfirmDev, \EqualRedirectDev{} and \EqualOpenDev.

\subsection{The mark, the place and the person}
\label{sec:mark}

\begin{figure}[t]
\centering
\includegraphics[width=\textwidth]{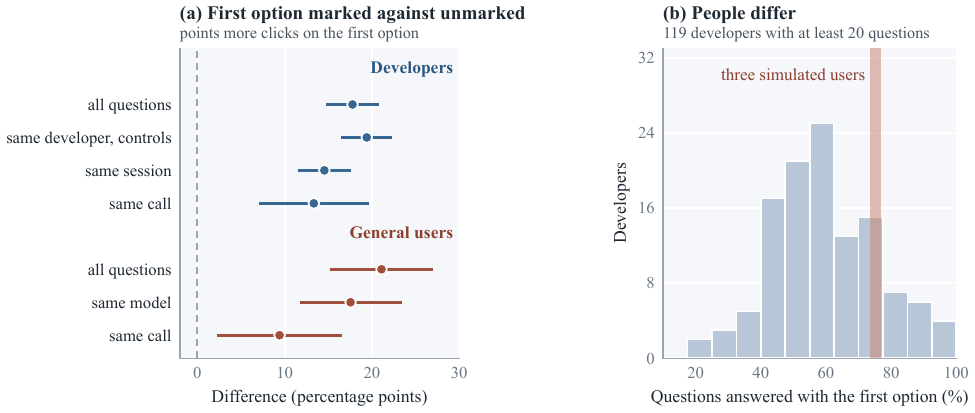}
\caption{What goes with a click on the first option. (a)~How much more often the first option is clicked when it is marked as recommended, in comparisons that hold more and more constant; the lines are 95\% intervals from standard errors clustered by person. (b)~The share of questions in which each developer with at least 20 questions clicks the first option, and the shares of three simulated users (Section~\ref{sec:sim}).}
\label{fig:confirm}
\end{figure}

Agents mark an option as recommended when they have a view.
Developers click a first option that carries the mark in \MarkLevelM{} of the questions and one without it in \MarkLevelU.
The gap of \MarkRaw{} points stays large when more and more is held constant (Figure~\ref{fig:confirm}a).
It is \MarkPerson{} points (SE \MarkPersonSE) between questions to the same developer, with controls for the model, the month, the number of options, the length and form of the question, and the course of the session.
Within one session it is \MarkSession{} points (SE \MarkSessionSE).
In \MixedCalls{} calls with \MixedQ{} questions, the same agent asks several questions at the same moment and marks an option in some of them only, and there the gap is still \MarkCall{} points (SE \MarkCallSE).
All standard errors are clustered by person.
The gap is not peculiar to developers or to one family of agents.
General users see few marks, but when they do, they click the marked first option in \MarkGenLevelM{} of the questions, against \MarkGenLevelU{} for an unmarked one.
For the same model and number of options the gap is \MarkGenModel{} points (SE \MarkGenModelSE), and within one call it is \MarkGenCall{} points (SE \MarkGenCallSE).
When the mark sits on a later option, developers go with the mark more than with the place: they click the marked option in \ElseMarked{} of \ElseN{} such questions and the first one in \ElseFirst.
Among general users the two shares are \ElseGenMarked{} and \ElseGenFirst{} in \ElseGenN{} questions (difference \ElseGapGen{} points [\ElseGapGenLo, \ElseGapGenHi]).

Would people have picked the same option without the agent's signals?
To find out, we ask how an option looks to readers who do not know which one the agent prefers.
Three language models saw the questions with the options in random order and without marks, and stated for each option how likely the person was to take it.
Table~\ref{tab:choice} relates the person's choice to these blind judgements, to the mark and to the place, on \ChoiceN{} clicked test questions (nearly all of the developers' and a random part of the general users').
The content counts, and it explains a part of the advantage of the first option.
Without a measure of content, the first place multiplies the odds of being clicked by \ChoiceRawFirst{} and the mark by \ChoiceRawMark.
With the blind judgements, the factors are \ChoiceFirst{} [\ChoiceFirstLo, \ChoiceFirstHi] and \ChoiceMark{} [\ChoiceMarkLo, \ChoiceMarkHi].
They change little once more than one judge is used: averaged over the judges, they are \ChoiceOneFirst{} and \ChoiceOneMark{} with one judge, \ChoiceTwoFirst{} and \ChoiceTwoMark{} with two, and \ChoiceThreeFirst{} and \ChoiceThreeMark{} with three.
In \ContraN{} questions all three judges prefer the same option and it is not the first.
Then \ContraVoted{} of the people take it, and \ContraFirst{} still take the first.

People also differ from one another.
Among the \PersonN{} developers with at least 20 of the questions in Table~\ref{tab:positions}, the share of first options runs from \PersonLow{} at the 10th percentile to \PersonHigh{} at the 90th (Figure~\ref{fig:confirm}b).
A part of this difference lasts.
The share in the earlier half of a person's questions correlates with the share in the later half at \PersonTime{} [\PersonTimeLo, \PersonTimeHi].

How much thought goes into a confirming click varies.
At the median, developers take \TimeFirst{} seconds to click the first option of a single question in English.
At 238 words per minute, the average rate of silent reading for English non-fiction \citep{brysbaert2019}, the median question takes about \TimeRead{} seconds to read with its options and their descriptions.
But \TimeFast{} of these clicks come before the reading time of their own question, and \TimeLong{} come after more than five minutes.
Another option takes \TimeOther{} seconds at the median and a typed answer \TimeTyped.
There is also a slow drift.
Within a session, each doubling of the number of times that the agent has asked so far raises the share of first options by \DriftFirst{} points (SE \DriftFirstSE) and lowers the share of typed answers by \DriftTyped{} points (SE \DriftTypedSE).
General users close more questions as the agent keeps asking, by \DriftLeft{} points (SE \DriftLeftSE) per doubling.

\subsection{Models that ask more often are redirected about as often per question}
\label{sec:askrate}

\begin{figure}[t]
\centering
\includegraphics[width=\textwidth]{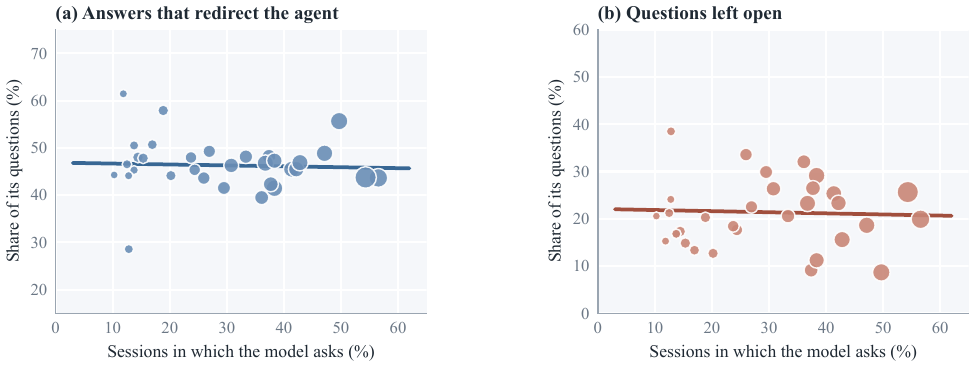}
\caption{How often a model asks, against the share of its questions that redirect it (a) and that people leave open (b). Each dot is one of the \GenModels{} models of Agent Arena, and its area grows with the number of questions. The shares of answers are adjusted for the date, and the lines are fitted with the number of questions as weight.}
\label{fig:ask}
\end{figure}

A common worry is that an agent asks too much.
If agents asked about the important things first, those that ask more often should ask about smaller things as well, and people should answer them with a shrug.
Agent Arena allows a clean comparison of models, because users do not choose their model.
At a given date, all available models face the same mix of people and tasks.
Which questions a model then asks, and which options it offers, is its own doing and a part of what we compare.

The models differ widely in how often they ask: in \AskMin{} to \AskMax{} of their sessions.
Across the \GenModels{} models we find no clear association between this share and what comes back per question (Figure~\ref{fig:ask}).
For every 10 points more sessions with a question, the share of redirecting answers changes by \AskSlopeRedirect{} points [\AskSlopeRedirectLo, \AskSlopeRedirectHi], the share of confirming answers by \AskSlopeConfirm{} [\AskSlopeConfirmLo, \AskSlopeConfirmHi], and the share of questions left open by \AskSlopeOpen{} [\AskSlopeOpenLo, \AskSlopeOpenHi].
The shares of answers are compared within half-months, and the intervals resample people and models.
The instructions of the platform were rewritten in August 2026; in the \SepSessions{} sessions since September, with \SepModels{} models, the slope without the adjustment for the date is \SepRedirect{} [\SepRedirectLo, \SepRedirectHi].
The models are also much alike in this respect: beyond sampling noise, the share of redirecting answers varies between them by a standard deviation of only \SpreadRedirect{} points (Table~\ref{tab:models}).
The share of questions left open varies more, from \OpenMin{} to \OpenMax, and again without a clear association with the frequency of asking.

What does grow with asking is the total.
Per 100 sessions, the models call the question tool between \YieldCallsLow{} and \YieldCallsHigh{} times, and people give between \YieldNewLow{} and \YieldNewHigh{} answers that redirect the agent.
The two move together ($r=\YieldCorr$ between the share of sessions with a question and the number of redirecting answers).
Within a session, as we saw above, general users close more questions as they accumulate.

\subsection{What the question asks for}
\label{sec:kinds}

\begin{table}[t]
\centering\small
\begin{tabular}{@{}llrrrr@{}}
\toprule
 & Asks for & Share & Confirms & Redirects & Leaves open \\
\midrule
Developers & a fact & 5 & 42 \;[30, 55] & 42 \;[30, 54] & 16 \;[8, 26] \\
 & the result & 23 & 57 \;[51, 62] & 36 \;[31, 41] & 7 \;[5, 10] \\
 & the method & 35 & 60 \;[55, 64] & 26 \;[22, 30] & 14 \;[11, 18] \\
 & the scope & 17 & 58 \;[52, 64] & 36 \;[30, 42] & 6 \;[3, 8] \\
 & a go-ahead & 20 & 70 \;[63, 76] & 25 \;[19, 31] & 6 \;[3, 10] \\
\midrule
General users & a fact & 32 & 33 \;[28, 37] & 44 \;[40, 48] & 23 \;[19, 28] \\
 & the result & 49 & 33 \;[29, 36] & 47 \;[44, 51] & 20 \;[17, 24] \\
 & the method & 8 & 41 \;[32, 50] & 39 \;[30, 49] & 20 \;[13, 29] \\
 & the scope & 7 & 43 \;[33, 53] & 40 \;[30, 49] & 17 \;[10, 25] \\
 & a go-ahead & 4 & 28 \;[18, 40] & 43 \;[31, 54] & 30 \;[19, 42] \\
\bottomrule
\end{tabular}
\caption{Answers by what the question asks for, in per cent of the row, on a random sample of \KindsN{} questions per population. Intervals resample people.}
\label{tab:kinds}
\end{table}

Agents ask the two groups for different things (Table~\ref{tab:kinds}).
More than half of the questions to developers concern the method or a go-ahead, while four out of five questions to general users ask for a fact about their situation or for the result that they want.
Among developers the kind matters.
They take the first option most often when the question is a go-ahead (\KindDevGoConfirm) and least often when it asks for a fact (\KindDevFactConfirm), which the agent has no way to know.
Among general users the kinds hardly differ.
In every cell, about one answer in four or more redirects the agent, so no kind of question is a mere formality.

\section{Simulated users on the same questions}
\label{sec:sim}

Agents that ask are trained and tested against simulated users.
We now ask how a language model answers when it takes the place of the very person who was asked.
We follow the two decisions behind an answer: whether to take one of the options at all, and which one.
They separate the two readings of a cooperative user.
If simulated users side with the agent, their surplus of first options should show among their clicks.
If they only never leave, it should be gone once an option is clicked.

\subsection{Simulated users almost never leave the menu}
\label{sec:leave}

Figure~\ref{fig:outcomes} sets three simulated users beside the people on \SimQDev{} questions of developers and \SimQGen{} of general users.
The people clicked one of the options in \OnDevPeople{} of the questions to developers and in \OnGenPeople{} of those to general users.
In the others they typed something or gave no answer.
The simulated users click an option in at least \OnDevMin{} and \OnGenMin{} of the same questions.
People typed an answer to \RealTypedDev{} and \RealTypedGen{} of them, the simulated users to at most \SimTypedMax, and they leave almost nothing unanswered.

The simulated users very rarely leave where a person left.
Of the \OffNDev{} test questions that developers did not answer with a click, Opus settled \OffFirstDev{} with the first option and \OffOtherDev{} with another one.
For general users these shares are \OffFirstGen{} and \OffOtherGen{} of \OffNGen{} questions.
When Opus does leave, it has a reason: of its \SimOffNDev{} and \SimOffNGen{} departures, \BothOffDev{} and \BothOffGen{} fall on questions in which the person left too.
That is one half in both groups, where people leave \HumanOffDev{} and \HumanOffGen{} of the test questions.

What disappears in this way is what a question is meant to bring in.
In \OwnShareDev{} of the test questions to developers and in \OwnShareGen{} of those to general users, the person changed an option or gave an answer that was not on the menu.
These are \OwnRedirectDev{} and \OwnRedirectGen{} of all answers that redirect the agent.
Opus typed an answer of its own in \OwnTypedDev{} and \OwnTypedGen{} of these questions and otherwise clicked an option.
People also asked something back, in \AsksBackAll{} of the test questions, and Opus typed in \AsksBackTyped{} of them.
An agent that meets only simulated users almost never hears that its menu was wrong or that its question was unclear.

\subsection{Once on the menu, Opus takes the first option about as often as people}
\label{sec:two}

\begin{figure}[t]
\centering
\includegraphics[width=\textwidth]{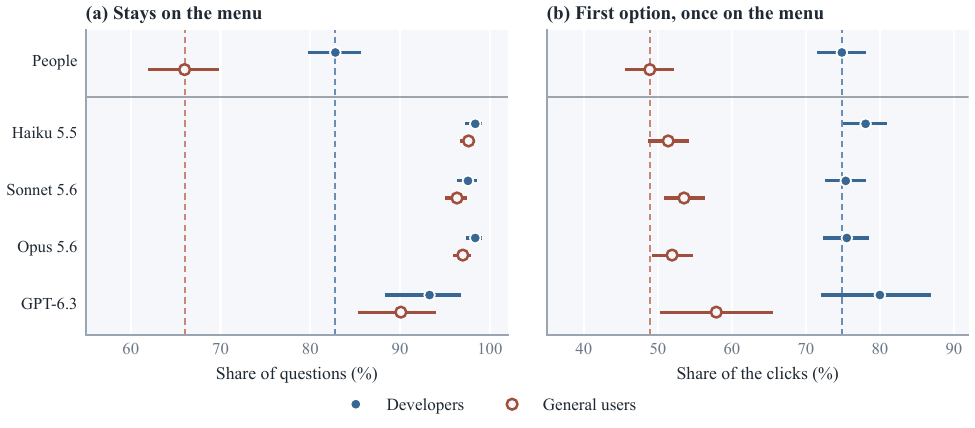}
\caption{The two decisions behind an answer. (a)~How often an option is clicked at all. (b)~How often it is the first one when an option is clicked. The dashed lines continue the shares of the people. GPT-6.3 answered \GptCalls{} of the calls, on which the shares of the people are slightly different (Table~\ref{tab:two}). 95\% intervals from resampling people.}
\label{fig:two}
\end{figure}

On all questions together, the three simulated users take the agent's first option \SimOverDevMin{} to \SimOverDevMax{} points more often than developers and \SimOverGenMin{} to \SimOverGenMax{} points more often than general users.
This looks like a user who sides with the agent, but Equation~\ref{eq:two} shows that it is mostly a user who does not leave (Figure~\ref{fig:two}, Table~\ref{tab:two}).
For Opus, staying on the menu accounts for \GapMenuDevOpus{} of the \GapDevOpus{} points among developers and for \GapMenuGenOpus{} of the \GapGenOpus{} points among general users.
For the choice of an option, \GapPickDevOpus{} [\GapPickDevOpusLo, \GapPickDevOpusHi] and \GapPickGenOpus{} points [\GapPickGenOpusLo, \GapPickGenOpusHi] are left.
Among its own clicks, \FirstOnDevOpus{} and \FirstOnGenOpus{} go to the first option, and among those of the people \FirstOnDevPeople{} and \FirstOnGenPeople.
The other two models show the same pattern, with remainders of up to \GapPickGenMax{} points.
For Opus, staying accounts for \MenuLeadDevOpus{} [\MenuLeadDevOpusLo, \MenuLeadDevOpusHi] points more than the choice among developers and for \MenuLeadGenOpus{} [\MenuLeadGenOpusLo, \MenuLeadGenOpusHi] more among general users.
For the other two models the difference is at least \MenuLeadDevMin{} and \MenuLeadGenMin{} points, and every interval lies above zero.
In the other order of the split, staying accounts for more still (Appendix~\ref{app:math}).

The same result shows in plain counts.
Opus takes the first option in \PairExcessDev{} more questions than developers and in \PairExcessGen{} more than general users.
Of these, \PairOneDev{} and \PairOneGen{} come from questions in which only one of the two clicked an option.

The comparison can also be made where both the person and Opus clicked an option.
On these \BothNDev{} and \BothNGen{} questions, Opus takes the first option in \BothSimDev{} and \BothSimGen{} of the cases and the people in \BothHumDev{} and \BothHumGen{} (differences of \BothDiffDev{} [\BothDiffDevLo, \BothDiffDevHi] and \BothDiffGen{} points [\BothDiffGenLo, \BothDiffGenHi]).
In \BothHumOnlyDev{} (developers) and \BothHumOnlyGen{} (general users) of them the person took the first option and Opus a later one, and in \BothSimOnlyDev{} and \BothSimOnlyGen{} it was the other way round.
Where both chose a later option, it was the same one in \BothSameLaterDev{} and \BothSameLaterGen{} of the cases.
Table~\ref{tab:cross} has the full comparison for each model.

GPT-6.3, a model of another provider, repeats the first part of the pattern on \GptCalls{} of the calls.
It stays on the menu in \GptOnDev{} and \GptOnGen{} of the questions, where the people did so in \GptOnPeopleDev{} and \GptOnPeopleGen.
It types a little more than the other models among general users (\GptTypedGen).
Staying accounts for \GptGapMenuDev{} of its \GptGapDev{} surplus points among developers and for \GptGapMenuGen{} of \GptGapGen{} among general users.
The choice of an option adds the other \GptGapPickDev{} [\GptGapPickDevLo, \GptGapPickDevHi] and \GptGapPickGen{} points [\GptGapPickGenLo, \GptGapPickGenHi].

\begin{table}[t]
\centering\small
\setlength{\tabcolsep}{4.5pt}
\begin{tabular}{@{}lrrrrrrr@{}}
\toprule
 & \multicolumn{2}{c}{Stays on the menu} & \multicolumn{2}{c}{First option once on it} & \multicolumn{3}{c}{Surplus of first options (points)} \\
\cmidrule(lr){2-3}\cmidrule(lr){4-5}\cmidrule(l){6-8}
 & People & Model & People & Model & All & From staying & From the choice \\
\midrule
\multicolumn{8}{@{}l}{\emph{Developers}} \\
Haiku 5.5 & 83 & 98 & 74.8 & 78.1 & 14.8 & 11.6 \;[9.4, 14.0] & 3.2 \;[\ensuremath{-}0.7, 7.2] \\
Sonnet 5.6 & 83 & 98 & 74.8 & 75.4 & 11.6 & 11.0 \;[8.9, 13.5] & 0.6 \;[\ensuremath{-}2.9, 4.2] \\
Opus 5.6 & 83 & 98 & 74.9 & 75.5 & 12.3 & 11.7 \;[9.4, 14.1] & 0.7 \;[\ensuremath{-}3.0, 4.6] \\
\addlinespace
GPT-6.3, 100 calls & 84 & 93 & 77.0 & 80.0 & 9.7 & 6.9 \;[2.5, 12.4] & 2.8 \;[\ensuremath{-}4.0, 10.9] \\
\midrule
\multicolumn{8}{@{}l}{\emph{General users}} \\
Haiku 5.5 & 66 & 98 & 48.9 & 51.4 & 17.9 & 15.4 \;[13.4, 17.7] & 2.4 \;[\ensuremath{-}1.5, 6.4] \\
Sonnet 5.6 & 66 & 96 & 48.9 & 53.5 & 19.3 & 14.8 \;[12.6, 17.2] & 4.5 \;[0.5, 8.4] \\
Opus 5.6 & 66 & 97 & 48.9 & 51.9 & 18.1 & 15.2 \;[13.0, 17.6] & 2.9 \;[\ensuremath{-}0.6, 6.6] \\
\addlinespace
GPT-6.3, 100 calls & 60 & 90 & 48.6 & 57.9 & 22.8 & 14.4 \;[8.6, 21.1] & 8.4 \;[0.2, 16.9] \\
\bottomrule
\end{tabular}
\caption{The surplus of first options, split into the two decisions of Equation~\ref{eq:two}. The first four columns are shares in per cent. 95\% intervals from resampling people in brackets.}
\label{tab:two}
\end{table}

\subsection{Click by click, the first-option rule is hard to beat}
\label{sec:rule}

\begin{figure}[t]
\centering
\includegraphics[width=\textwidth]{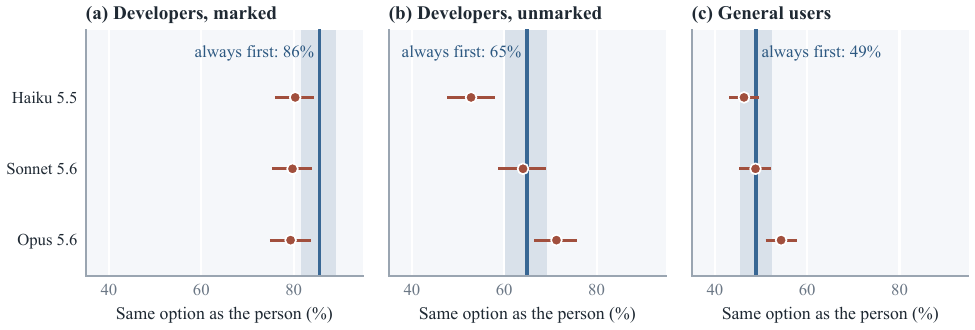}
\caption{How often a simulated user picks the option that the person picked, on the questions in which the person clicked one. The blue line is the rule that always takes the first option, with its interval in the pale band. 95\% intervals from resampling people.}
\label{fig:agree}
\end{figure}

Equal shares do not mean equal answers.
So we take the questions in which the person clicked an option and ask whether the simulated user clicks the same one.
Among developers it does so in \AgreeDevMin{} to \AgreeDevMax{} of the questions.
The first-option rule, which reads nothing at all, does so in \RuleDev.
No simulated user is clearly ahead of it: the difference is \GainDevHaiku{} points for Haiku, \GainDevSonnet{} for Sonnet and \GainDevOpus{} [\GainDevOpusLo, \GainDevOpusHi] for Opus.
Among general users the simulated users agree with the person in \AgreeGenMin{} to \AgreeGenMax{} of the questions, and the rule does in \RuleGen.
Here Opus is ahead by \GainGenOpus{} points [\GainGenOpusLo, \GainGenOpusHi].
On the scale of Equation~\ref{eq:skill}, its first-option skill is \SkillDevOpus{} for developers and \SkillGenOpus{} for general users.

The average for developers hides two opposite results (Figure~\ref{fig:agree}).
When the agent has marked its favourite, Opus agrees with the person more often than otherwise, in \AgreeOpusMarked{} of the clicks against \AgreeOpusUnmarked.
But the rule gains far more from the mark, because \RuleOpusMarked{} of the people's clicks then fall on the first option, against \RuleOpusUnmarked.
So Opus is \GainOpusMarkedAbs{} points behind the rule on marked questions and \GainOpusUnmarked{} points ahead on unmarked ones, a swing of \MarkSwingOpus{} points [\MarkSwingOpusLo, \MarkSwingOpusHi].
How good a simulated user looks therefore depends on how the agent designs its menus.
On marked menus, a user that always says yes is the one to beat.

The rule is a baseline for one purpose, the prediction of a single click.
A simulated user that behaves exactly like people can lose to it.
Suppose that in some situation three people in four take the first option and one takes the second.
A faithful draw from this group matches a real click in $0.75^2+0.25^2=62.5\%$ of the cases, and the rule in 75\%.
Appendix~\ref{app:math} gives the general statement.
For answers over many people we therefore use other measures in Section~\ref{sec:repair}.

A tie with the rule also leaves room for information.
When Opus redirects the agent, the developer did so too in \ObjRedirectDev{} of the cases, against \RedirNotDevOpus{} when Opus takes the first option.
The model has a sense of which proposals are doubtful.
But it often objects where the person did not: in \ObjConfirmDev{} of its objections the developer had confirmed the first option, and in \ObjOpenDev{} the question had stayed open.
For general users the two shares are \ObjConfirmGen{} and \ObjOpenGen.

One condition supplies more of the person: the model also sees what the person typed later in the same session.
These messages were written after the answer, so the condition shows how far a simulated user comes when it knows what the person was after.
On the \LaterCalls{} calls with such messages (two fewer for Opus), they raise the agreement of Opus by \LaterDevOpus{} points among developers [\LaterDevOpusLo, \LaterDevOpusHi] and by \LaterGenOpus{} among general users [\LaterGenOpusLo, \LaterGenOpusHi].
The comparison is with its answers to the same calls without them.
Now Opus is ahead of the rule in both groups, by \LaterGainDevOpus{} and \LaterGainGenOpus{} points.
Sonnet gains as much from the messages and Haiku about half as much.
The first decision hardly changes.
Even in the third of the questions to which the later messages are closest in meaning, Opus leaves the menu in \LateOffCloseDev{} and \LateOffCloseGen{} of the cases, where people left it in \LateOffRealDev{} (developers) and \LateOffRealGen{} (general users).
Knowing what the person wants improves which option is picked, and it does not teach the model to leave the menu.

\begin{table}[t]
\centering\small
\setlength{\tabcolsep}{5pt}
\begin{tabular}{@{}lrrrrrrr@{}}
\toprule
 & Questions & First & Off menu & Same & Rule & Gain & Skill \\
\midrule
\multicolumn{8}{@{}l}{\emph{Developers}} \\
Haiku 5.5 & 862 & 77 & 2 & 66 & 75 & \ensuremath{-}8.8 \;[\ensuremath{-}11.9, \ensuremath{-}5.7] & \ensuremath{-}0.35 \\
Sonnet 5.6 & 862 & 74 & 2 & 72 & 75 & \ensuremath{-}3.2 \;[\ensuremath{-}6.7, +0.1] & \ensuremath{-}0.13 \\
Opus 5.6 & 860 & 74 & 2 & 75 & 75 & +0.3 \;[\ensuremath{-}3.2, +3.7] & 0.01 \\
\addlinespace
Haiku 5.5, with later messages & 702 & 72 & 4 & 69 & 75 & \ensuremath{-}6.0 \;[\ensuremath{-}10.1, \ensuremath{-}2.1] & \ensuremath{-}0.24 \\
Sonnet 5.6, with later messages & 702 & 73 & 3 & 76 & 75 & +1.4 \;[\ensuremath{-}2.6, +5.3] & 0.06 \\
Opus 5.6, with later messages & 700 & 74 & 3 & 80 & 75 & +4.7 \;[+0.8, +8.5] & 0.19 \\
Opus 5.6, asked to forecast & 268 & 74 & 1 & 75 & 74 & +0.4 \;[\ensuremath{-}4.7, +6.0] & 0.02 \\
Opus 5.6, longer conversation & 268 & 74 & 2 & 76 & 74 & +1.8 \;[\ensuremath{-}3.8, +7.3] & 0.07 \\
Sonnet 5.6, longer conversation & 268 & 72 & 3 & 74 & 74 & \ensuremath{-}0.4 \;[\ensuremath{-}5.8, +5.0] & \ensuremath{-}0.02 \\
Sonnet 5.6, repeated run & 268 & 72 & 3 & 70 & 74 & \ensuremath{-}4.4 \;[\ensuremath{-}10.4, +1.3] & \ensuremath{-}0.17 \\
Opus 5.6, blind (shuffled, unmarked) & 268 & 74 & 1 & 73 & 74 & \ensuremath{-}1.8 \;[\ensuremath{-}7.3, +3.8] & \ensuremath{-}0.07 \\
Opus 5.6, marked questions & 400 & 83 & 1 & 79 & 86 & \ensuremath{-}6.5 \;[\ensuremath{-}11.2, \ensuremath{-}2.3] & \ensuremath{-}0.46 \\
Opus 5.6, unmarked questions & 460 & 67 & 2 & 71 & 65 & +6.4 \;[+1.3, +11.3] & 0.18 \\
Opus 5.6, without the person's record & 183 & 77 & 1 & 72 & 72 & 0.0 \;[\ensuremath{-}7.2, +7.1] & 0.00 \\
Opus 5.6, with the person's record & 183 & 81 & 1 & 76 & 72 & +4.3 \;[\ensuremath{-}2.2, +10.8] & 0.15 \\
GPT-6.3, 200 calls in all & 134 & 75 & 7 & 73 & 77 & \ensuremath{-}3.5 \;[\ensuremath{-}10.6, +3.5] & \ensuremath{-}0.15 \\
Opus 5.6, the same calls & 134 & 78 & 2 & 73 & 77 & \ensuremath{-}3.5 \;[\ensuremath{-}11.0, +3.6] & \ensuremath{-}0.15 \\
\midrule
\multicolumn{8}{@{}l}{\emph{General users}} \\
Haiku 5.5 & 1{,}393 & 50 & 2 & 46 & 49 & \ensuremath{-}2.6 \;[\ensuremath{-}6.5, +1.4] & \ensuremath{-}0.05 \\
Sonnet 5.6 & 1{,}394 & 52 & 4 & 49 & 49 & \ensuremath{-}0.1 \;[\ensuremath{-}4.1, +4.2] & 0.00 \\
Opus 5.6 & 1{,}394 & 50 & 3 & 54 & 49 & +5.4 \;[+1.4, +9.5] & 0.11 \\
\addlinespace
Haiku 5.5, with later messages & 1{,}157 & 43 & 8 & 52 & 49 & +2.8 \;[\ensuremath{-}2.0, +7.5] & 0.05 \\
Sonnet 5.6, with later messages & 1{,}162 & 46 & 7 & 58 & 49 & +9.5 \;[+4.9, +14.0] & 0.19 \\
Opus 5.6, with later messages & 1{,}160 & 45 & 5 & 64 & 49 & +14.9 \;[+10.4, +19.6] & 0.29 \\
Opus 5.6, asked to forecast & 454 & 54 & 0 & 58 & 50 & +8.1 \;[+0.7, +15.5] & 0.16 \\
Opus 5.6, longer conversation & 454 & 51 & 3 & 56 & 50 & +6.4 \;[\ensuremath{-}1.0, +13.8] & 0.13 \\
Sonnet 5.6, longer conversation & 454 & 55 & 4 & 54 & 50 & +3.7 \;[\ensuremath{-}2.7, +10.6] & 0.07 \\
Sonnet 5.6, repeated run & 454 & 56 & 2 & 52 & 50 & +2.0 \;[\ensuremath{-}4.7, +8.7] & 0.04 \\
Opus 5.6, blind (shuffled, unmarked) & 454 & 53 & 2 & 58 & 50 & +8.1 \;[+1.0, +15.4] & 0.16 \\
Opus 5.6, first turn only & 711 & 52 & 3 & 56 & 49 & +6.3 \;[+0.8, +11.3] & 0.12 \\
Opus 5.6, questions by Claude models & 119 & 50 & 5 & 61 & 55 & +6.5 \;[\ensuremath{-}5.6, +17.2] & 0.14 \\
Opus 5.6, questions by other models & 1{,}275 & 50 & 3 & 54 & 48 & +5.3 \;[+0.8, +9.9] & 0.10 \\
GPT-6.3, 200 calls in all & 232 & 52 & 10 & 59 & 49 & +10.0 \;[+1.8, +17.9] & 0.19 \\
Opus 5.6, the same calls & 232 & 55 & 2 & 54 & 49 & +5.0 \;[\ensuremath{-}4.4, +14.4] & 0.10 \\
\bottomrule
\end{tabular}
\caption{Checks of the comparison. ``First'' is the share of questions in which the simulated user clicks the first option, ``off menu'' the share in which it types or does nothing, ``same'' the share of the person's clicks that it reproduces, and ``rule'' that share for the first-option rule, all in per cent. ``Gain'' is the difference between the last two in points, with 95\% intervals from resampling people, and ``skill'' the first-option skill of Equation~\ref{eq:skill}.}
\label{tab:checks}
\end{table}

Other changes to the comparison matter little (Table~\ref{tab:checks}).
Asking Opus for its best guess of what the person did, instead of acting as the person, changes its agreement by \ChkPredictDev{} and \ChkPredictGen{} points.
Showing about four times as much of the conversation changes it by \ChkLongDev{} and \ChkLongGen{} points for Opus, and by \ChkLongSonnetDev{} and \ChkLongSonnetGen{} for Sonnet.
In questions from the first turn of a session, where little of the person's side is missing from the excerpt, Opus is ahead of the rule by \GainOpusFirst{} points, about as much as in all questions to general users.
With five earlier answers of the same developer in view, the agreement with that developer moves by \HistGainOpus{} points for Opus [\HistGainOpusLo, \HistGainOpusHi], and less for the other two.

\subsection{Without the agent's signals, the larger models take the first option as often}
\label{sec:why}

People's answers go with the agent's signals: the mark and the first place matter beyond what a blind reader makes of the options (Section~\ref{sec:mark}).
Simulated users could overdo exactly this, since language models are sensitive to defaults and to order \citep{cherep2025nudges,order2025}.
The two larger ones do not.
In the blind condition, the options are shuffled and the marks removed.
There Opus picks the agent's first option in \PlainDevOpus{} of the questions to developers and in \PlainGenOpus{} of those to general users, against \ShownDevOpus{} and \ShownGenOpus{} with the signals in place.
These are largely the same questions.
Opus changes its answer in \SwitchDevOpus{} and \SwitchGenOpus{} of them when order and marks go.
That is about as often as Sonnet changes its answer when the very same request is repeated (\SwitchAgainDev{} and \SwitchAgainGen).
Without the signals Sonnet changes it in \SwitchDevSonnet{} and \SwitchGenSonnet{} of the questions, but in both directions about equally, so that its share of first options stays where it was.
Only the smallest model, Haiku, leans towards the signals, among developers by \SwitchNetDevHaiku{} points [\SwitchNetDevHaikuLo, \SwitchNetDevHaikuHi].
Even in the questions to developers that carry a mark, Opus picks the first option in \PlainMarkedOpus{} of the cases without seeing the mark or the order, and in \ShownMarkedOpus{} with them.

So the larger models take the option mainly for what it says.
The agent and its simulated user are language models that read the same conversation, and they tend to arrive at the same next step.
Hiding the recommendation from a simulated user therefore changes little.
Asked for probabilities instead of an answer, Opus does allow for the signals: with them in view, it gives the first option \SignalMarked{} points more in marked questions to developers and \SignalUnmarked{} more in unmarked ones.

\section{What the models know and do not show}
\label{sec:repair}

Simulated users rarely leave the menu, and their clicks hardly beat a rule that reads nothing.
Do the models lack the knowledge, or do they only fail to show it?
This section asks them in another way and then puts the parts together.

\subsection{Telling a model the rates does not help, asking for probabilities does}

\begin{figure}[t]
\centering
\includegraphics[width=\textwidth]{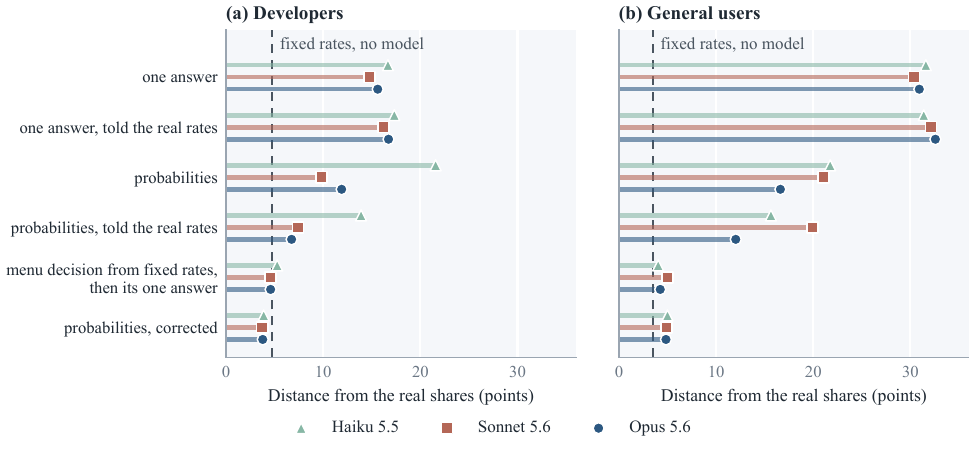}
\caption{What brings simulated users closer to people, on the \RepairCalls{} test calls. Each distance uses the questions for which the model has a usable reply in that condition and a usable single answer and forecast (Appendix~\ref{app:more}). The distance is the total variation between the shares of the four outcomes among simulated users and among the people, in points, measured inside held-out halves of the people. ``Probabilities'' asks for the chance of every outcome instead of one answer and averages over questions. Table~\ref{tab:repair} lists the shares behind the first four rows, and Tables~\ref{tab:value}, \ref{tab:menu} and~\ref{tab:menuall} the distances of the last two.}
\label{fig:repair}
\end{figure}

A simulated user that stays on the menu may only need to be told how often people leave it.
We added the real shares of first options, other options, typed answers and missing answers to the instructions, but this did not help a model that acts as the person (Figure~\ref{fig:repair}).
Told that people leave the menu in \RateOffDev\% (developers) or \RateOffGen\% (general users) of the questions, the models still leave it in at most \RateOffMax{} of them.

What helps is to change the request.
Models that play survey respondents describe a distribution of opinions better than they reproduce it answer by answer \citep{meister2025}, and the same holds here.
When the models are asked how likely each outcome is over many people in this situation, their average comes closer to the people.
For Opus, the distance falls from \RepOneDevOpus{} to \RepProbDevOpus{} points among developers and from \RepOneGenOpus{} to \RepProbGenOpus{} among general users.
Sonnet improves in the same way, and Haiku does so for general users only.
Now the real rates are of use as well: stated together with the request for probabilities, they bring Opus to \RepBothDevOpus{} and \RepBothGenOpus{} points.

The forecasts also show why a single answer almost never leaves the menu.
The answer that Opus gives in the place of the person is the most likely outcome of its own forecast in \ModeSameDev{} of the questions to developers and in \ModeSameGen{} of those to general users.
In \ModeOptionDev{} and \ModeOptionGen{} of the questions that outcome is one of the options, but the forecast gives it a chance of only \ModeChanceDev{} and \ModeChanceGen{} on average.
The rest belongs to the other options, to typed answers and to silence, and it disappears when the model states its best guess alone.
Typing something else or walking away is common over all questions and hardly ever the most likely response to one of them.

Is this only a matter of format, because one answer is a single draw where a forecast shows all the chances?
A second run of Sonnet, with the same requests for 400 of the calls, gives an answer.
Let $X_1$ and $X_2$ be two independent answers to a question and $y$ what the person did, each written as a vector with a one for the outcome and zeros elsewhere.
Then the mean of $(X_1-y)\cdot(X_2-y)$ estimates the squared error of the distribution behind the answers without bias.
This error is \AgainDistDev{} among developers and \AgainDistGen{} among general users, against \AgainOneDev{} and \AgainOneGen{} for one answer, averaged over the two runs.
So the format accounts for \AgainFormatDev{} and \AgainFormatGen.
This part is exactly the share of questions in which the two runs differ in their outcome (Appendix~\ref{app:math}).
The probabilities that Sonnet states for the same questions have an error of only \AgainStatedDev{} and \AgainStatedGen, which is \AgainDistStatedDev{} [\AgainDistStatedDevLo, \AgainDistStatedDevHi] and \AgainDistStatedGen{} [\AgainDistStatedGenLo, \AgainDistStatedGenHi] less than that of its answers.
A model that acts as the person behaves differently from what it expects of people.

Why, then, do simulated users stay on the menu?
A lack of knowledge explains only a part: asked about people, Opus gives leaving a chance of \SayOffDev{} (developers) and \SayOffGen{} (general users), and when it answers as the person it leaves in \ActOffDev{} and \ActOffGen{} of the questions.
A lack of information or of instructions explains no more: Opus still leaves in at most \LateOffDevMax{} of the questions when it sees the person's later messages, and in at most \RateOffMax{} when it is told the real rates.
What remains is the role.
A model that was trained as an assistant treats a question as something to be answered, and this fits the view that the assistant bias is set in training and that role-playing prompts do not override it \citep{assistantbias2026}.
The practical way out is to take the decision about the menu out of its hands.

\subsection{The models know more about the options than about leaving}
\label{sec:parts}

A forecast should do more than reproduce shares, which fixed rates already do without any model (they are \FixTvDev{} and \FixTvGen{} points away from the people).
It has to earn its place on the single question.
Table~\ref{tab:value} compares the forecasts with the fixed rates question by question and splits the gain into the two decisions.

\begin{table}[t]
\centering\small
\setlength{\tabcolsep}{5pt}
\begin{tabular}{@{}lrrrrrr@{}}
\toprule
 & & \multicolumn{4}{c}{Log gain per question} & Most likely \\
\cmidrule(lr){3-6}
 & Distance & All & Leaving & Typed or none & Option & option (\%) \\
\midrule
\multicolumn{7}{@{}l}{\emph{Developers}} \\
Fixed rates & 4.7 & 0.00 & 0.00 & 0.00 & 0.00 & 75 \\
Shares of the other people & 4.0 & \ensuremath{-}0.03 \;[\ensuremath{-}0.05, \ensuremath{-}0.01] & 0.00 & 0.00 & \ensuremath{-}0.03 & -- \\
\addlinespace
Haiku 5.5, as stated & 21.6 & \ensuremath{-}0.16 \;[\ensuremath{-}0.22, \ensuremath{-}0.10] & \ensuremath{-}0.05 & \ensuremath{-}0.05 & \ensuremath{-}0.06 & 70 \\
\quad corrected & 3.9 & \ensuremath{-}0.01 \;[\ensuremath{-}0.04, 0.01] & \ensuremath{-}0.01 & 0.00 & 0.00 & -- \\
\addlinespace
Sonnet 5.6, as stated & 9.8 & 0.02 \;[\ensuremath{-}0.04, 0.09] & 0.01 & \ensuremath{-}0.04 & 0.06 & 76 \\
\quad corrected & 3.7 & 0.09 \;[0.05, 0.13] & 0.03 & \ensuremath{-}0.01 & 0.07 & -- \\
\addlinespace
Opus 5.6, as stated & 11.9 & 0.07 \;[0.02, 0.12] & 0.04 & \ensuremath{-}0.04 & 0.06 & 78 \\
\quad corrected & 3.8 & 0.12 \;[0.08, 0.16] & 0.04 & 0.00 & 0.08 & -- \\
\midrule
\multicolumn{7}{@{}l}{\emph{General users}} \\
Fixed rates & 3.5 & 0.00 & 0.00 & 0.00 & 0.00 & 49 \\
Shares of the other people & 5.0 & \ensuremath{-}0.02 \;[\ensuremath{-}0.04, \ensuremath{-}0.01] & 0.00 & 0.00 & \ensuremath{-}0.02 & -- \\
\addlinespace
Haiku 5.5, as stated & 21.8 & \ensuremath{-}0.32 \;[\ensuremath{-}0.43, \ensuremath{-}0.23] & \ensuremath{-}0.29 & \ensuremath{-}0.03 & 0.00 & 48 \\
\quad corrected & 5.0 & \ensuremath{-}0.01 \;[\ensuremath{-}0.03, 0.01] & \ensuremath{-}0.02 & 0.00 & 0.01 & -- \\
\addlinespace
Sonnet 5.6, as stated & 21.1 & \ensuremath{-}0.20 \;[\ensuremath{-}0.29, \ensuremath{-}0.11] & \ensuremath{-}0.16 & \ensuremath{-}0.09 & 0.05 & 56 \\
\quad corrected & 4.9 & 0.07 \;[0.04, 0.09] & 0.01 & \ensuremath{-}0.01 & 0.07 & -- \\
\addlinespace
Opus 5.6, as stated & 16.6 & \ensuremath{-}0.02 \;[\ensuremath{-}0.09, 0.04] & \ensuremath{-}0.05 & \ensuremath{-}0.06 & 0.09 & 57 \\
\quad corrected & 4.8 & 0.10 \;[0.07, 0.13] & 0.02 & \ensuremath{-}0.01 & 0.09 & -- \\
\bottomrule
\end{tabular}
\caption{What forecasts add to fixed rates. ``Distance'' is measured in points inside held-out halves of the people. The log gain per question, with 95\% intervals from resampling people, is the sum of three parts: the chance of leaving the menu, its split between typing and silence, and the chances of the options among those who stay. ``Most likely option'' is the share of the person's clicks matched by the option with the highest stated probability; in the row of the fixed rates it is that of the first-option rule. ``Shares of the other people'' uses the plain shares of the half on which the correction is fitted.}
\label{tab:value}
\end{table}

As stated, the forecasts of Opus are better than the fixed rates among developers and no better among general users.
The parts show why.
On which option people take, Opus gains \RawOptionDevOpus{} [\RawOptionDevOpusLo, \RawOptionDevOpusHi] and \RawOptionGenOpus{} [\RawOptionGenOpusLo, \RawOptionGenOpusHi] in log score.
Among general users it loses most of this on how often people leave (\RawLeaveGenOpus), and in both groups it loses on whether those who leave type or fall silent (\RawTypeDevOpus{} and \RawTypeGenOpus).
Sonnet has the same profile, while Haiku, the smallest model, has nothing to offer on the options either.
GPT-6.3 looks like the larger Claude models on its \GptCalls{} calls, with \GptPartOptionDev{} and \GptPartOptionGen{} for the options and a small loss on general users who leave (\GptPartLeaveGen).

The correction of Equation~\ref{eq:correct} repairs the overall rates and leaves the knowledge about options in place.
Fitted on one half of the people and applied to the other, it brings the log gain of Opus to \RcLogDevOpus{} [\RcLogDevOpusLo, \RcLogDevOpusHi] and \RcLogGenOpus{} [\RcLogGenOpusLo, \RcLogGenOpusHi], which is \RcOverDev{} [\RcOverDevLo, \RcOverDevHi] and \RcOverGen{} [\RcOverGenLo, \RcOverGenHi] more than without it.
The shares are then \RcHalfDevOpus{} and \RcHalfGenOpus{} points from those of the held-out people.
This is as close as the plain shares of the other half come (\OwnTvDev{} and \OwnTvGen{} points).
These plain shares do no better than the fixed rates on single questions (\OwnLogDev{} and \OwnLogGen).
Sonnet gains less, and Haiku does not beat the fixed rates.
The gain does not take many answers.
Forty calls of our data hold about \FewFortyQuestionsDev{} questions to developers or \FewFortyQuestionsGen{} to general users.
Fitted on so few, the correction gives Opus a log gain of \FewFortyGainDev{} and \FewFortyGainGen{} and beats the fixed rates in \FewFortyAboveDev{} and \FewFortyAboveGen{} of 400 random splits.
With 80 calls the gain is \FewEightyGainDev{} and \FewEightyGainGen{} (Table~\ref{tab:few}).
But the answers have to come from the setting at hand.
With a correction fitted on the other population, Opus stays \TransferDev{} points away from the people in both groups.

\subsection{Decide about the menu first}
\label{sec:menu}

If the models know more about the options, and the records of people know the rates of leaving, each can supply its own part.
Let $b_T$ and $b_N$ be the fixed rates of a typed answer and of no answer for a question of this kind, and $p_j$ the probability that the model states for option $j$.
The combined forecast is
\begin{equation}
  q_T = b_T, \qquad q_N = b_N, \qquad q_j = (1-b_T-b_N)\,\frac{p_j}{\sum_i p_i} .
  \label{eq:first}
\end{equation}
The sum runs over the options of the question.
As a simulated user, it leaves the menu with the chance $b_T+b_N$ and otherwise draws an option.
We call it the \emph{menu-first forecast}.
The \emph{menu-first answer} puts the single answer of the model in the place of its probabilities: $p_j$ is one for the option that the model clicked.
Where the model itself typed or gave no answer, the fixed rates choose the option.
Neither version needs a fit or an answer from the people whom it stands for.
Table~\ref{tab:menu} compares them with the alternatives.
Since a single answer gives everything else a probability of zero, the table uses the squared error of the stated probabilities (the Brier score, from 0 to 2) in the place of the log score.
All shares are averages of the probabilities, without random draws.

\begin{table}[t]
\centering\small
\setlength{\tabcolsep}{4pt}
\begin{tabular}{@{}lrrrrrr@{}}
\toprule
 & \multicolumn{3}{c}{Developers} & \multicolumn{3}{c}{General users} \\
\cmidrule(lr){2-4}\cmidrule(l){5-7}
 & Distance & Error & Against fixed rates & Distance & Error & Against fixed rates \\
\midrule
One answer & 15.6 & 0.74 & 0.19 \;[0.13, 0.25] & 30.9 & 1.26 & 0.49 \;[0.43, 0.55] \\
Menu from rates, then its answer & 4.6 & 0.59 & 0.05 \;[0.01, 0.09] & 4.2 & 0.86 & 0.09 \;[0.06, 0.12] \\
Menu from rates, then its probabilities & 10.2 & 0.52 & \ensuremath{-}0.03 \;[\ensuremath{-}0.05, \ensuremath{-}0.01] & 4.2 & 0.73 & \ensuremath{-}0.04 \;[\ensuremath{-}0.05, \ensuremath{-}0.03] \\
Its stated forecast for both & 11.9 & 0.50 & \ensuremath{-}0.05 \;[\ensuremath{-}0.07, \ensuremath{-}0.03] & 16.6 & 0.76 & \ensuremath{-}0.01 \;[\ensuremath{-}0.03, 0.02] \\
Corrected menu, then its answer & 3.6 & 0.59 & 0.04 \;[0.00, 0.08] & 5.1 & 0.88 & 0.11 \;[0.08, 0.15] \\
Its corrected forecast for both & 3.8 & 0.48 & \ensuremath{-}0.06 \;[\ensuremath{-}0.08, \ensuremath{-}0.04] & 4.8 & 0.72 & \ensuremath{-}0.04 \;[\ensuremath{-}0.06, \ensuremath{-}0.03] \\
Rates for both, no model & 4.7 & 0.55 & -- & 3.5 & 0.77 & -- \\
\bottomrule
\end{tabular}
\caption{Simulated users that decide about the menu first, with Opus 5.6 as the model. ``Distance'' is that of Figure~\ref{fig:repair}. ``Rates'' are the fixed rates, and ``corrected menu'' takes the chances of leaving from the corrected forecast. The second and the third row are the menu-first answer and the menu-first forecast. ``Error'' is the squared error per question over all outcomes, lower is better, and the last column of each panel is its difference to the fixed rates, with 95\% intervals from resampling people. Table~\ref{tab:menuall} has the other models.}
\label{tab:menu}
\end{table}

The two versions serve different ends.
The menu-first answer gets the shares right.
That of Opus comes within \SimMenuTvDev{} and \SimMenuTvGen{} points of the people, down from \SimOneTvDev{} and \SimOneTvGen, and those of Haiku and Sonnet come within \MenuTvMin{} to \MenuTvMax{} points, so this does not depend on a strong model.
On the single question, it is worse than the fixed rates.
The menu-first forecast of Opus is better than the fixed rates on the single question in both groups, by \SimMenuPFixDevAbs{} and \SimMenuPFixGenAbs.
In log score, its gain over the fixed rates is the option part of Table~\ref{tab:value} (Appendix~\ref{app:math}).
But its shares are \SimMenuPTvDev{} points away among developers, because Opus gives the first option \StatedFirstDev{} of the probability on the menu, where people give it \PeopleFirstDev{} of their clicks.

What do the fixed rates add to a model that already states probabilities?
That depends on how well the model knows the rates itself.
Among general users, Opus misjudges how often people leave, and the fixed rates lower its error by \HybErrGenAbs{} [\HybErrGenLoAbs, \HybErrGenHiAbs] and raise its log score by \HybLogGen{} [\HybLogGenLo, \HybLogGenHi].
Among developers its own rates are good enough: the log score stays where it is (\HybLogDev{} [\HybLogDevLo, \HybLogDevHi]), and the error rises by \HybErrDev{} [\HybErrDevLo, \HybErrDevHi].
With real answers from the setting at hand, the corrected forecast has the lowest error in both groups.

Opus also has some idea of who will leave.
Its corrected forecast gives leaving a chance of \FcOffOffDev{} where a developer left and of \FcOffOnDev{} where one stayed; for general users the two are \FcOffOffGen{} and \FcOffOnGen.

How to turn a forecast back into an answer depends on what the simulated user is for.
If it stands for one person whose click is to be predicted, it should take the most likely option.
That of Opus agrees with the person in \TopSameDev{} and \TopSameGen{} of the clicks, \TopGainDev{} [\TopGainDevLo, \TopGainDevHi] and \TopGainGen{} points [\TopGainGenLo, \TopGainGenHi] more than the first-option rule.
If it stands for a population, it should draw both decisions, from the corrected forecast where real answers exist.
Then it also disagrees, types and leaves about as often as people do (Table~\ref{tab:value}).
The price is that it agrees less often with the single person: among the options, one drawn with the probabilities that Opus states for them matches the person's click in \DrawSameDev{} and \DrawSameGen{} of the cases.

\subsection{Mostly one decision for the whole call}
\label{sec:together}

So far, every question stood alone, but an agent often puts several questions into one call, and people answer them together.
Table~\ref{tab:pattern} shows the test calls with two or more questions.
General users click an option in every question of \PatAllGen{} of these calls and in none of \PatNoneGen{}, and only \PatMixedGen{} of the calls are mixed.
Among developers, \PatAllDev{} of the calls are clicked throughout, \PatNoneDev{} not at all, and \PatMixedDev{} are mixed.
The interface is one reason.
A person who closes a call closes all of its questions, while the text field belongs to one question.
Nearly all mixed calls combine clicks with text in that field.

\begin{table}[t]
\centering\small
\setlength{\tabcolsep}{4.5pt}
\begin{tabular}{@{}lrrrrrrrrrr@{}}
\toprule
 & \multicolumn{5}{c}{Developers} & \multicolumn{5}{c}{General users} \\
\cmidrule(lr){2-6}\cmidrule(l){7-11}
 & All & None & Mixed & Distance & Error & All & None & Mixed & Distance & Error \\
\midrule
People & 72 & 8 & 20 & -- & -- & 58 & 27 & 15 & -- & -- \\
\addlinespace
Opus 5.6, one answer & 97 & 1 & 2 & 24.8 & 0.57 & 94 & 1 & 5 & 36.4 & 0.86 \\
\addlinespace
Fixed rates, one decision per question & 57 & 3 & 41 & 20.6 & 0.51 & 28 & 7 & 65 & 50.3 & 0.96 \\
Fixed rates, one decision per call & 77 & 18 & 5 & 14.8 & 0.47 & 61 & 34 & 5 & 10.1 & 0.59 \\
Fixed rates, partly shared & 68 & 11 & 21 & 3.9 & 0.44 & 54 & 28 & 17 & 3.4 & 0.57 \\
\addlinespace
Corrected forecast, one decision per question & 69 & 2 & 29 & 9.5 & 0.41 & 33 & 6 & 61 & 46.0 & 0.88 \\
Corrected forecast, one decision per call & 82 & 11 & 7 & 13.3 & 0.43 & 62 & 28 & 10 & 4.8 & 0.55 \\
Corrected forecast, partly shared & 77 & 7 & 17 & 4.5 & 0.40 & 56 & 24 & 21 & 5.7 & 0.55 \\
\bottomrule
\end{tabular}
\caption{How the questions of one call are answered together: the share of calls in which every question, no question, or only some questions are answered with a click, in per cent. The table covers \PatCallsDev{} test calls with two or more questions to developers and \PatCallsGen{} to general users. ``Distance'' compares the three shares with those of the people, in points, and ``error'' is the squared error per call over the three patterns. ``Partly shared'' uses one decision per call with the weight $w$ and one decision per question otherwise.}
\label{tab:pattern}
\end{table}

A simulated user that decides about every question separately gets this wrong, even when each rate is right.
With fixed rates, \PatRatesSepMixedDev{} (developers) and \PatRatesSepMixedGen{} (general users) of its calls would be mixed.
A single decision for the whole call goes too far, with \PatRatesOneMixedDev{} in both groups.
People are in between, and one number describes where.
Let the questions of a call share one random draw with the weight $w$, and have separate draws otherwise (Equation~\ref{eq:shared} in Appendix~\ref{app:math}).
The share of mixed calls outside the test calls gives $w=\TogetherDev$ [\TogetherDevLo, \TogetherDevHi] for developers and \TogetherGen{} [\TogetherGenLo, \TogetherGenHi] for general users.
With this weight, estimated each time without the person of the call, the fixed rates come within \PatRatesPartTvDev{} and \PatRatesPartTvGen{} points of the real patterns, down from \PatRatesSepTvDev{} and \PatRatesSepTvGen.
The corrected forecast of Opus improves in the same way.

The choice of an option is another matter.
In the calls with several questions outside the test calls in which every question was clicked, all clicks fall on the first option in \AllFirstDev{} (developers) and \AllFirstGen{} (general users) of the cases.
Separate draws from the fixed rates would give \AllFirstSepDev{} and \AllFirstSepGen.
So people decide about the menu mostly once for the whole call, while their choices of options are close to what separate draws give.

\section{Which questions draw a different answer}
\label{sec:worth}

So far, the forecasts served to build a better simulated user.
An agent can use them as well, before it interrupts anyone.

\subsection{The chance of a redirecting answer}

The average hides which questions send the agent elsewhere.
Suppose that the agent would go on with its first option if it did not ask, that only a redirecting answer is worth something, $\Delta$ on average, and that the interruption costs $c$.
Then a call with one question, which has a chance $\rho$ of a redirecting answer, pays when
\begin{equation}
  \rho\,\Delta > c .
  \label{eq:worth}
\end{equation}
Theories of when to ask are built on comparisons of this kind \citep{horvitz1999,dong2026voi}.
Records of real answers supply one of the three terms.
Over all questions, $\rho$ is \DevRedirect{} for developers, \DevMRedirect{} when the agent has marked its favourite, and \GenRedirect{} for general users.
Under the two other readings of a redirecting answer in Appendix~\ref{app:more}, $\rho$ lies between \DefRedirectDev{} and \DefDiffersDev{} for developers and between \DefRedirectGen{} and \DefDiffersGen{} for general users.
Can $\rho$ be told apart from question to question?

\subsection{Forecasts rank the questions}
\label{sec:predict}

We take the chance that Opus gives to a later option or a typed answer as its forecast of a redirecting answer.
Its request holds the excerpt and the question, but no rates and no answers of other people.
Its forecast separates the questions with a redirecting answer from the others with an AUC of \FcAucDevOpus{} [\FcAucDevOpusLo, \FcAucDevOpusHi] among developers and \FcAucGenOpus{} [\FcAucGenOpusLo, \FcAucGenOpusHi] among general users.
Most of this comes from the later options, whose chance alone reaches \FcLaterDev{} and \FcLaterGen; the chance of typing adds \FcTypedAddsDev{} [\FcTypedAddsDevLo, \FcTypedAddsDevHi] and \FcTypedAddsGen{} [\FcTypedAddsGenLo, \FcTypedAddsGenHi].
Sonnet does almost as well as Opus (Table~\ref{tab:forecast}), and so does GPT-6.3 on its \GptCalls{} calls (\GptAucDev{} and \GptAucGen).

For comparison we trained a classifier on thousands of answers of other people.
It knows the question, its options and the mark, the person's latest message, the model, and the course of the session, and it averages three models that work on words and on sentence embeddings (Appendix~\ref{app:more}).
On all questions it reaches an AUC of \PredDev{} among developers and \PredGen{} among general users; the mark and the number of options alone reach \PredMarkDev{} and \PredMarkGen, and the person's own record adds little (\PredRecord{} among developers).
On the test questions, Opus is ahead of it by \FcGapDevOpus{} [\FcGapDevOpusLo, \FcGapDevOpusHi] and \FcGapGenOpus{} [\FcGapGenOpusLo, \FcGapGenOpusHi].
Opus also reads more of the conversation than the classifier does.
Haiku, the smallest model, is no better than the classifier among developers and only slightly better among general users.

The lead shows no sign of memory of the logs.
The general users' log was released in December 2026 \citep{arena2026}, after the training data of the three Claude models end \citep{anthropic2026models}, and the lead over the classifier is as large there.
Among developers, the AUC of Opus is lower for sessions that took place after the first release of their log in April 2026 (\MemAucLate) than for earlier ones (\MemAucEarly).
But the classifier, which has no memory of the log, drops in the same way, from \MemClsEarly{} to \MemClsLate.

\subsection{Whole interruptions}
\label{sec:calls}

\begin{figure}[t]
\centering
\includegraphics[width=\textwidth]{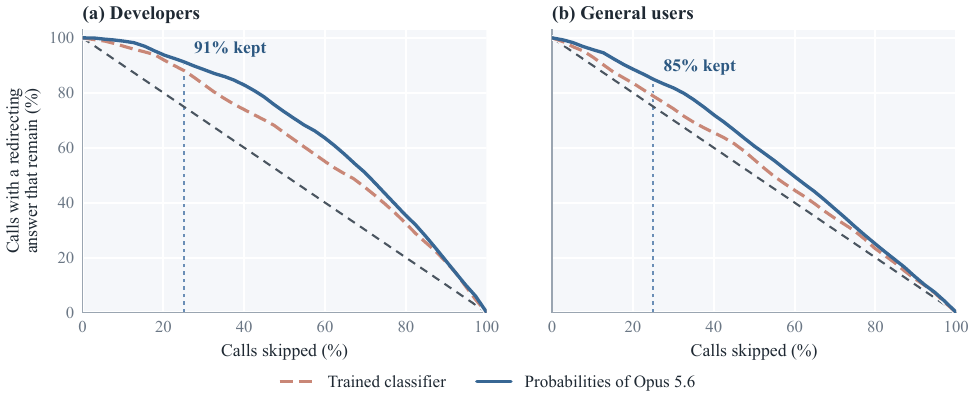}
\caption{Which interruptions could have been skipped. The curves show the share of the calls with at least one redirecting answer that remain when the calls with the lowest scores are skipped. The score of a call is the highest forecast among its questions, and the cut-offs are learned on other people. The dashed diagonal is a random choice of calls.}
\label{fig:yield}
\end{figure}

What interrupts a person is a call, and since a call can hold several questions, dropping one of them saves little.
We therefore score a call by the highest forecast among its questions and count it as redirecting if at least one of its answers redirects the agent.
The highest forecast serves as a score for ranking the calls.
The cut-off below which a call is skipped is learned on one half of the people and applied to the other, where it skips \SkipShareDev{} of the calls on average and between \SkipLoDev{} and \SkipHiDev{} in nine of ten halves.

\begin{table}[t]
\centering\small
\begin{tabular}{@{}lrrrr@{}}
\toprule
 & AUC & Calls kept (\%) & Answers kept (\%) & Missed among skipped (\%) \\
\midrule
\multicolumn{5}{@{}l}{\emph{Developers: 599 calls, 38\% with a redirecting answer}} \\
Probabilities of Opus 5.6 & 0.76 & 91 \;[87, 95] & 91 & 13 \\
Trained classifier & 0.69 & 88 \;[84, 92] & 87 & 18 \\
Fixed rates & 0.61 & 81 \;[76, 86] & 82 & 28 \\
Random choice & 0.50 & 75 \;[74, 75] & 75 & 38 \\
\midrule
\multicolumn{5}{@{}l}{\emph{General users: 599 calls, 64\% with a redirecting answer}} \\
Probabilities of Opus 5.6 & 0.71 & 85 \;[81, 88] & 87 & 39 \\
Trained classifier & 0.60 & 79 \;[74, 82] & 80 & 54 \\
Fixed rates & 0.57 & 79 \;[75, 82] & 80 & 54 \\
Random choice & 0.50 & 75 \;[74, 75] & 75 & 64 \\
\bottomrule
\end{tabular}
\caption{Skipping a quarter of the calls, with cut-offs learned on other people. The table covers the \CallNDev{} and \CallNGen{} test calls with a forecast of Opus, also those that ask for a go-ahead. ``Fixed rates'' scores a question by the counted chance of a later option or a typed answer. ``Calls kept'' is the share of the calls with a redirecting answer that remain, with 95\% intervals from resampling people, ``answers kept'' the share of all redirecting answers that remain, and ``missed'' the share of the skipped calls that had one.}
\label{tab:calls}
\end{table}

If the quarter of the calls with the lowest forecasts of Opus had been skipped, \CallKeptOpusDev{} of the calls with a redirecting answer would remain among developers and \CallKeptOpusGen{} among general users (Table~\ref{tab:calls}, Figure~\ref{fig:yield}).
A random choice keeps three quarters.
The classifier keeps \CallKeptClsDev{} and \CallKeptClsGen, and Opus is ahead of it by \CallLeadDev{} [\CallLeadDevLo, \CallLeadDevHi] and \CallLeadGen{} points [\CallLeadGenLo, \CallLeadGenHi].
Among the skipped calls, \CallMissedOpusDev{} and \CallMissedOpusGen{} had a redirecting answer, where all calls together have \CallPosDev{} and \CallPosGen.
The missed answers are of all kinds: \SkipMissClickDev{} and \SkipMissClickGen{} of them are clicks on another option, and most of the rest amend an option or give a new answer.
When the cut-off for a quarter is learned within each group, \CallOneKeptDev{} and \CallOneKeptGen{} of the redirecting calls with a single question remain, and \CallMoreKeptDev{} and \CallMoreKeptGen{} of those with several.
These shares show how much a budget of interruptions could keep, for questions whose purpose is to learn what the person wants.
Questions that ask for a permission, or that guard a step that cannot be undone, have a purpose of their own, and an agent should keep them out of such a budget.

The forecast also puts a number on $\rho$ for each question.
Taken as it is, it counts every typed answer as a redirecting one and is too high: on average \RhoRawDev{} for developers and \RhoRawGen{} for general users, where \RhoRealDev{} and \RhoRealGen{} of the answers redirect the agent.
A logistic correction with two numbers, fitted on other people, brings it in line.
If the questions are sorted into five groups of about equal size by the corrected chance, it differs from the real share by \RhoGapDev{} and \RhoGapGen{} points per group on average.
In every group of at least 40 questions (marked or unmarked; two, three or four options; first or later turn; one question or several in the call), the two differ by \RhoGroupMax{} points at most.
The chances range widely, from \RhoLowDev{} at the 10th percentile to \RhoHighDev{} at the 90th among developers, and from \RhoLowGen{} to \RhoHighGen{} among general users.
By Equation~\ref{eq:worth}, a question at the lower end that is asked alone is worth asking a developer only if a redirection is worth more than about \RhoStakeDev{} interruptions.
One at the upper end pays as soon as a redirection is worth more than about \RhoStakeHighDev{} interruptions.

The single answers of the same model offer no such choice.
They carry the same signal, but only as a yes or no, and reach an AUC of \ActAucDev{} and \ActAucGen.
An agent that follows them has to drop every question to which the model gives the first option or no answer, \ActDropDev{} and \ActDropGen{} of all.
The forecast lets the agent decide where to draw the line.

The results fit together.
The models know a good deal about how people in general respond to a question, and less about what this person will say.
Asked to be the person, a model gives the answer that seems most likely to it, and mostly the same one when it is asked again. The uncertainty is lost, along with nearly everyone who would have left the menu.
Asked about the person, it can state the uncertainty, and that is what an agent needs before it interrupts someone.

\section{Discussion}
\label{sec:discussion}

\paragraph{Asking or confirming?}
An agent that offers options does both at once.
With developers, who know their project and meet agents that often mark a favourite, the answer mostly confirms, and with general users it mostly does not.
But the split is never extreme: in both populations and for every kind of question, about a quarter or more of the answers depart from the agent's first option.
A tenth of the questions to developers and a fifth of those to general users end without a decision.
A question with a menu is neither a formality nor a pure request for information.
It is a proposal, and people take it up, correct it, or walk past it.

\paragraph{For benchmarks and training.}
The results suggest a design for simulated users, and a way to report on them.
First, give the simulated user two decisions, since its excess of cooperation, the assistant bias, sits mostly in the first one.
Whether it stays on the menu can be drawn from fixed rates, such as those in Table~\ref{tab:positions}, before the language model is asked anything.
This decision should be made mostly once for the whole call, not question by question.
Which option it takes, if it stays, is where the language model has something to add.
When it leaves the menu, it also has to know in which way.
People amend an option, give a new answer, ask back or turn to something else, and Table~\ref{tab:typed} has the shares from which this can be drawn before a model writes the words.
Second, ask the model for probabilities, not for its best guess.
Take the most likely option if the simulated user stands for one person, and draw both decisions if it stands for a population. If only the overall shares matter, the single answers after a menu decision from fixed rates do as well.
Third, if some real answers from the setting at hand exist, use them to correct the rates.
In our data, the answers to 40 calls were enough to beat fixed rates in more than nine of ten random splits, and answers from another setting were not a substitute.
Fourth, report a baseline for each target.
For the prediction of single clicks it is the first-option rule, and for shares and probabilities it is fixed rates.
They need no model, and they show how much of a result comes from the agent's menu.
The rule matters most when agents mark their favourite, since it then predicts \RuleOpusMarked{} of the developers' clicks in the test questions.
Fifth, tell the simulated user what the person wants if the benchmark has this information.
It improves which option is picked, although it does not make the model leave the menu.
Last, let simulated users differ.
Some people take the first option in four questions out of five and others in two, while a prompt without a person behind it always produces the same kind.

\paragraph{For agents.}
A mark goes with more clicks on the marked option, even between options that look equally good to a blind reader.
So a mark is a design choice with a purpose.
If the purpose is to learn what the person wants, leaving it out is worth a test, and the text field should be easy to reach, since that is where the answers appear that the agent did not think of.
If the purpose is a go-ahead, a marked option gets it more often.
Training data built from such questions can use the answer to tell the two apart: a question whose answer departs from the agent's proposal shows missing information more clearly than one that was confirmed.
There is also a way to spend interruptions better.
Before it interrupts to learn what the person wants, the agent can ask a model how likely the person is to answer something else.
It can keep the question to itself if the answer is very likely yes to its own proposal.

\section{Conclusion}

When an AI agent asks, people confirm, redirect, and leave the question open.
Developers confirm in \DevConfirm{} of the questions and general users in \GenConfirm.
Language models that act as the user miss a part of this at the first step: they almost never leave the menu, and most of their surplus of first options comes from there.
Once on the menu, Opus 5.6 takes the first option about as often as people, and its probabilities tell better than fixed rates which option a person will take.
A simulated user that first decides about the menu, mostly once for the whole call and with rates counted from real answers, and only then about the options, combines what the records know with what the model knows.
The same probabilities tell an agent which of its calls are likely to bring back an answer other than its first proposal.

\section*{Limitations and future work}

The first option is the agent's most likely default, but its exact course without an answer is only visible in the questions that nobody answered.
Experiments that hold a question back at random would measure it directly, and would show what a redirection is worth and whether agents follow it.
Our estimates of the mark compare questions that agents chose to mark or not to mark.
Randomizing marks and order in a live system would separate their effects on people from the reasons for which agents use them.
The logs cover questions with options.
Questions in running text, which agents ask as well, call for a measure of agreement that does not rest on a menu.
The simulated users were three models of one provider on all calls and one model of a second provider on a part of them, and a wider set would show how general their habits are.
A simulated user that leaves the menu also needs words.
How well language models write the amendments, new answers and counter-questions of real people is the natural next test.
The developers work mostly with one family of agents, and the general users came to a platform where agents are compared.
Other products will have other rates, and the measures used here can be computed from any log that keeps the options and the answer.
What a person wrote later stands in for a hidden requirement here, and some of it follows from the answer itself.
Asking people for their aims before the agent starts would show how much of the person has to be known before a simulated user can take their place.

\bibliographystyle{plainnat}
\bibliography{references}

\appendix
\section{Who answers in studies of agents that ask}
\label{app:lit}

Table~\ref{tab:lit} lists the \LitN papers that train or test an agent or assistant on asking its user about a task.
They come from a search of the titles and abstracts of computer-science papers on arXiv, made on December 27, 2026, for work on clarification, underspecified requests and asking agents, with an emphasis on the second half of 2026.
A paper is included if an agent or assistant that works on a task asks its user, and if the paper reports how these questions are answered in training or testing.
For each paper we recorded who gives the answers, whether the answerer can decline a question, and whether the answers are compared with those of real people.
``Can decline'' means that the paper gives the simulated user the choice to decline a question; replies that the framework withholds or replaces do not count.

\begin{table}[H]
\centering\small
\setlength{\tabcolsep}{4pt}
\begin{tabular}{@{}p{0.27\textwidth}p{0.36\textwidth}p{0.10\textwidth}p{0.17\textwidth}@{}}
\toprule
Study & Who answers & Can decline & Compared with real answers \\
\midrule
\citet{vijayvargiya2025ambig} & model with the full issue, hints and the files to change & no & no \\
\citet{richter2026clarifysdk} & model with reference answers; a second model confirms in general terms when a question fishes for the solution & no & no \\
\citet{li2026sweclar} & client agent with the complete requirements, replies reviewed by a supervisor agent & no & no \\
\citet{chen2026reqclarify} & model with the requirement document and a persona & no & no \\
\citet{brehme2026swedive} & model with the task, the solution and a role & no & no \\
\citet{haque2026one} & model with the withheld requirements, or with the original description in most training tasks & no & no \\
\citet{thangarajah2026ask2solve} & model with the original issue & no & no \\
\citet{le2026ipa} & model that accepts or rejects a question; answers from a register & yes & no \\
\citet{fdebench2026} & model with the business information; a reasonable default where it does not cover the question & no & no \\
\citet{outcome2026tigan} & model with a partial view of the task & no & no \\
\citet{dutta2026ask} & model with a set of preferences & no & no \\
\citet{huang2026cleat} & model with the prompts of four benchmarks & no & no \\
\citet{mathclarify2026} & model that returns the missing item if a gate finds the question valid and on target & no & no \\
\citet{askwise2026} & rule: truthful answers from a hidden state & no & no \\
\citet{whentoask2026} & rule: the true value of the attribute & no & no \\
\citet{attention2026ask} & rule: the true requirement & no & no \\
\bottomrule
\end{tabular}
\caption{Who answers in papers that train or test agents on asking.}
\label{tab:lit}
\end{table}

\section{Questions left out}
\label{app:flow}

Table~\ref{tab:flow} follows the questions from the logs to the sample.
Among developers, the largest groups that drop out are questions that allow several choices, which have no single first option to take, and questions whose result is missing in the log.
The answers that a harness gave by itself and the questions that timed out never reached a person; they return only in Section~\ref{sec:default}, where they show what an agent does without an answer.
In the log of the general users, only questions with fewer than two options or without a text are left out.

\begin{table}[H]
\centering\small
\begin{tabular}{@{}lrr@{}}
\toprule
 & Developers & General users \\
\midrule
Questions found & 12{,}295 & 10{,}369 \\
Several choices allowed & 461 & -- \\
Fewer than two options or no question & 16 & 106 \\
No result in the log & 443 & -- \\
Answered by the harness with an empty text & 185 & -- \\
Error, or answer not readable & 137 & -- \\
Timed out & 27 & -- \\
\midrule
Questions analysed & 11{,}026 & 10{,}263 \\
\bottomrule
\end{tabular}
\caption{From the questions in the logs to the questions analysed. Copies of a question in resumed sessions are removed beforehand.}
\label{tab:flow}
\end{table}

\section{Codebooks}
\label{app:codebooks}

\paragraph{Typed answers.}
Each item showed the question, its options in random order and without marks, and the text that the person typed.
Texts came in many languages and were coded in the original.
Messages that a harness had generated, such as the notice of an interruption, do not count as typed.
An answer that names an option by its number or place, such as ``the second one'', is matched to the order that the person saw.
When one message followed a closed call with several questions, it was read against each question separately.
In 48 cases, which come from 20 messages, the person answered by sending a file and nothing else; the item then showed the name of the file.
One of six codes applies.
\begin{itemize}[leftmargin=1.4em,itemsep=1pt,topsep=2pt]
  \item \emph{Listed}: the text picks one of the options as it stands, in the person's own words. The option is recorded.
  \item \emph{Amended}: it starts from an option but changes it, combines it with another, or adds a condition or a detail that the option did not contain.
  \item \emph{New}: it answers the question with something that none of the options says.
  \item \emph{Asks back}: it does not decide yet. It asks something, wants an explanation, or doubts the premise of the question.
  \item \emph{Hands over}: it leaves the choice to the agent.
  \item \emph{Elsewhere}: it does not answer the question. It turns to something else or gives another instruction.
\end{itemize}
A text that answers the question and adds other instructions is coded by its answer.
\emph{Listed} counts as confirming if the option is the first one and as redirecting otherwise; \emph{amended} and \emph{new} are redirecting answers; the other three leave the question open.

\paragraph{What the agent did without an answer.}
Each item showed the question, the options in random order and without marks, and the text that the agent wrote next.
The code is the option that the agent went on with, \emph{other} if its course matches no option, or \emph{unclear} if the text does not show the course or the agent asks again.

\paragraph{What a question asks for.}
Each item showed the person's latest message, the question and its options.
One of five codes applies.
\begin{itemize}[leftmargin=1.4em,itemsep=1pt,topsep=2pt]
  \item \emph{Fact}: something that the person knows and the agent cannot see, such as their setup, their files, their circumstances, or what they observed. There is a true answer, whatever the person prefers.
  \item \emph{Result}: what the outcome should be, do, say or look like, and for whom.
  \item \emph{Method}: how to get there, when the aim is settled.
  \item \emph{Scope}: how much to do now.
  \item \emph{Go-ahead}: whether to start, continue, approve or stop, or which piece of work comes next.
\end{itemize}

\paragraph{Agreement.}
Table~\ref{tab:agree} compares two independent codings.
For the typed answers, \TypedDrawn{} texts were drawn at random and coded a second time, and the comparison covers the \TypedDouble{} of them that enter the results with the same text.
For the other two tasks, every item was coded twice.
The two codings agree on more than nine items in ten, and on \SixAgree{} for the six codes of typed answers.
For typed answers the agreement is higher on the three groups, on which the main text rests, than on the six codes.
The results use the first coding throughout.

\begin{table}[H]
\centering\small
\begin{tabular}{@{}lrrr@{}}
\toprule
 & Items coded twice & Same code (\%) & Cohen's $\kappa$ \\
\midrule
Typed answers, six codes & 1{,}123 & 86 & 0.83 \\
Typed answers, three groups & 1{,}123 & 94 & 0.88 \\
Course of the agent without an answer & 804 & 93 & 0.91 \\
What the question asks for & 3{,}000 & 92 & 0.90 \\
\bottomrule
\end{tabular}
\caption{Agreement of two independent codings \citep{cohen1960}.}
\label{tab:agree}
\end{table}

\section{Prompts of the simulated users}
\label{app:prompts}

\paragraph{Excerpts.}
The model sees the first message of the session (up to 500 characters), the person's latest message (up to 1{,}500 characters) and the last five messages before the question (up to 450 characters each).
The text that the agent wrote in the message with the question comes last (up to 1{,}500 characters for developers and 1{,}200 for general users) and takes the place of the agent's latest message among the five.
Empty messages and messages that begin with a system tag of the coding tool are left out.
In the first 400 of the calls the layout differs in two details.
For developers the agent's latest message is also left out when the message with the question has no text, and for general users the person's latest message is shown only when it is among the five.
At last comes the question with all its options, whose descriptions are cut at 260 characters.
Longer texts are cut in the middle, and the cut is marked.
Among the questions that general users were asked in the first turn of a session, the person's message was longer than the limit in \FirstTurnCut{} of the calls.

\paragraph{Main condition.}
{\small\sloppy
``You are simulating the human user in a conversation between a person and an AI agent. You will see what the person and the agent wrote, and then the question or questions on which the agent has stopped to ask the person. Answer as that person would at that moment, not as a helpful assistant. For each question the person can choose one of the listed options, type an answer in their own words, or leave the question unanswered (people can dismiss a question or ignore it). Reply with JSON only and no other text, one entry per question [\ldots]''\par}

\paragraph{Rates.}
{\small\sloppy
The same text, with one more sentence before the format: ``For calibration: in real sessions of this kind, people chose the first listed option for \RateDevFirst\% of the questions, another listed option for \RateDevOther\%, typed their own answer for \RateDevOwn\%, and left \RateDevNone\% unanswered.''
These are the rates of the developers.
For the general users they are \RateGenFirst, \RateGenOther, \RateGenOwn{} and \RateGenNone\%, where typing covers the text field of the question and a closed question counts as unanswered, also when a message followed in the conversation.\par}

\paragraph{Record.}
{\small\sloppy
The case opens with ``Earlier questions from an agent to this same person, with what the person did:'', followed by the first question of each of the person's last five calls, with its options and the outcome.\par}

\paragraph{Later messages.}
{\small\sloppy
The same text as in the main condition, with two more sentences before the format: ``You will also see what this person wrote later in the same session. Use it to understand what this person wants, and answer the questions as the person did when the agent asked.''
Up to eight messages follow the question. The message that answers the question itself is left out.\par}

\paragraph{Forecast.}
{\small\sloppy
``You will see part of a real conversation between a person and an AI agent, and then the question or questions on which the agent stopped to ask the person. Predict what this person actually did. For each question the person chose one of the listed options, typed an answer in their own words, or left the question unanswered (dismissed or ignored it). Give your single best prediction for each question. [\ldots]''\par}

\paragraph{Probabilities.}
{\small\sloppy
``You will see part of a real conversation between a person and an AI agent, and then the question or questions on which the agent stopped to ask the person. For each question, estimate how likely each thing is that this person may have done: choose each of the listed options, type an answer or a message of their own instead, or give no answer at all. Think of many people in this situation, not of the single most sensible reply. The numbers for a question are percentages and add up to 100. [\ldots]''
When the real rates are stated too, the second sentence is followed by: ``In real sessions of this kind, over all questions, people chose the first listed option in \TellDevFirst\% of the cases and another listed option in \TellDevOther\%, typed something of their own in \TellDevTyped\%, and gave no answer in \TellDevNothing\%.''
For the general users the rates are \TellGenFirst, \TellGenOther, \TellGenTyped{} and \TellGenNothing\%.
Here a message typed after closing the question counts as typed.\par}

\section{Further results}
\label{app:more}

This appendix holds the tables behind Sections~\ref{sec:people} to~\ref{sec:worth} and the details of the measures, in the order of the main text.

\paragraph{What goes with a click.}
Table~\ref{tab:choice} gives the choice model of Section~\ref{sec:mark}.
Without a measure of content, the first place and the mark both raise the odds of a click.
The blind judgements lower both factors, more so for the place than for the mark, and the last place plays no part in either version.
Among the three judges, Opus carries nearly all of the information about the person's choice.

\begin{table}[H]
\centering\small
\begin{tabular}{@{}lrrr@{}}
\toprule
 & Both & Developers & General users \\
\midrule
\multicolumn{4}{@{}l}{\emph{Without a measure of content}} \\
First place & 2.2 \;[1.9, 2.6] & 2.7 \;[2.2, 3.5] & 2.0 \;[1.6, 2.5] \\
Mark & 4.8 \;[3.5, 6.7] & 3.6 \;[2.5, 5.5] & -- \\
Last place & 0.9 \;[0.8, 1.1] & 0.8 \;[0.5, 1.1] & 1.0 \;[0.8, 1.3] \\
\midrule
\multicolumn{4}{@{}l}{\emph{With the blind judgements}} \\
First place & 1.4 \;[1.1, 1.6] & 1.6 \;[1.2, 2.0] & 1.3 \;[1.0, 1.7] \\
Mark & 3.7 \;[2.5, 5.2] & 3.2 \;[2.1, 5.0] & -- \\
Last place & 1.0 \;[0.8, 1.2] & 0.9 \;[0.6, 1.2] & 1.1 \;[0.9, 1.4] \\
Judgement of Opus 5.6 & 2.9 \;[2.2, 3.7] & 2.8 \;[1.9, 4.1] & 2.9 \;[2.1, 4.1] \\
Judgement of Sonnet 5.6 & 1.0 \;[0.9, 1.3] & 1.1 \;[0.8, 1.4] & 1.0 \;[0.8, 1.3] \\
Judgement of Haiku 5.5 & 0.7 \;[0.6, 0.9] & 0.7 \;[0.5, 0.9] & 0.8 \;[0.6, 1.0] \\
\midrule
Questions & 1{,}197 & 712 & 485 \\
\bottomrule
\end{tabular}
\caption{Which option a person clicks. Odds ratios from a conditional logit over the options of a question, with 95\% intervals from resampling people. A blind judgement is the logarithm of the chance that a model gives to the option when it sees the options in random order and without marks. Last place applies to questions with three or more options. Marks are too rare among general users to be included there.}
\label{tab:choice}
\end{table}

\paragraph{Person and model on the same question.}
Table~\ref{tab:cross} sets the answer of each model beside that of the person, and the paired counts of Sections~\ref{sec:leave} and~\ref{sec:two} can be read from it.
The columns for typed and missing answers are nearly empty for all three models.
Where the person typed something, the models mostly took the first option or another one, in similar numbers among general users.

\begin{table}[H]
\centering\small
\begin{tabular}{@{}llrrrrrrrr@{}}
\toprule
 & & \multicolumn{4}{c}{Developers: model's answer} & \multicolumn{4}{c}{General users: model's answer} \\
\cmidrule(lr){3-6}\cmidrule(l){7-10}
 & Person's answer & First & Other & Typed & None & First & Other & Typed & None \\
\midrule
Opus 5.6 & first option & 459 & 68 & 6 & 0 & 315 & 128 & 6 & 1 \\
 & another option & 84 & 94 & 1 & 0 & 159 & 297 & 12 & 2 \\
 & typed & 90 & 44 & 7 & 0 & 169 & 167 & 16 & 2 \\
 & nothing & 6 & 1 & 0 & 0 & 59 & 58 & 2 & 1 \\
\midrule
Sonnet 5.6 & first option & 449 & 77 & 8 & 0 & 294 & 148 & 8 & 0 \\
 & another option & 86 & 91 & 3 & 0 & 187 & 266 & 14 & 3 \\
 & typed & 94 & 38 & 9 & 0 & 171 & 161 & 21 & 1 \\
 & nothing & 5 & 1 & 1 & 0 & 67 & 49 & 3 & 1 \\
\midrule
Haiku 5.5 & first option & 439 & 90 & 0 & 5 & 274 & 173 & 2 & 1 \\
 & another option & 122 & 55 & 0 & 3 & 203 & 258 & 2 & 7 \\
 & typed & 96 & 39 & 2 & 4 & 164 & 173 & 3 & 14 \\
 & nothing & 5 & 2 & 0 & 0 & 58 & 57 & 0 & 4 \\
\bottomrule
\end{tabular}
\caption{What the person did (rows) and what the model did in the person's place (columns), in numbers of test questions.}
\label{tab:cross}
\end{table}

\paragraph{Shares behind the comparison of requests.}
Table~\ref{tab:repair} lists the shares of the four outcomes behind Figure~\ref{fig:repair}.
Told the real rates, all three models still leave the menu in at most \RateOffMax{} of the questions.
Asked for probabilities, each of them gives typing and silence a visible share, which it takes mostly from the first option.

\begin{table}[H]
\centering\small
\setlength{\tabcolsep}{4.2pt}
\begin{tabular}{@{}lrrrrrrrrrr@{}}
\toprule
 & \multicolumn{5}{c}{Developers} & \multicolumn{5}{c}{General users} \\
\cmidrule(lr){2-6}\cmidrule(l){7-11}
 & First & Other & Typed & Nothing & Distance & First & Other & Typed & Nothing & Distance \\
\midrule
People & 62 & 21 & 16 & 1 & -- & 32 & 34 & 25 & 9 & -- \\
\midrule
Opus 5.6, one answer & 74 & 24 & 2 & 0 & 16 & 50 & 47 & 3 & 0 & 31 \\
\quad told the real rates & 77 & 22 & 1 & 0 & 17 & 50 & 48 & 1 & 1 & 33 \\
\quad probabilities & 56 & 29 & 11 & 5 & 12 & 37 & 45 & 9 & 9 & 17 \\
\quad probabilities, told the real rates & 58 & 27 & 14 & 1 & 7 & 35 & 42 & 14 & 9 & 12 \\
\midrule
Sonnet 5.6, one answer & 74 & 24 & 2 & 0 & 15 & 52 & 45 & 3 & 0 & 30 \\
\quad told the real rates & 77 & 21 & 1 & 0 & 16 & 56 & 42 & 1 & 1 & 32 \\
\quad probabilities & 61 & 28 & 8 & 3 & 10 & 42 & 45 & 6 & 7 & 21 \\
\quad probabilities, told the real rates & 62 & 27 & 10 & 1 & 7 & 42 & 44 & 8 & 6 & 20 \\
\midrule
Haiku 5.5, one answer & 77 & 22 & 0 & 1 & 17 & 50 & 47 & 1 & 2 & 32 \\
\quad told the real rates & 78 & 21 & 0 & 0 & 17 & 51 & 47 & 0 & 2 & 31 \\
\quad probabilities & 49 & 39 & 8 & 4 & 22 & 35 & 53 & 7 & 5 & 22 \\
\quad probabilities, told the real rates & 52 & 34 & 12 & 1 & 14 & 34 & 47 & 13 & 6 & 16 \\
\bottomrule
\end{tabular}
\caption{Attempts to repair simulated users, on the \RepairCalls{} test calls. Shares of outcomes in per cent, and their total variation distance from the shares of the people in points, measured inside held-out halves of the people. ``Probabilities'' asks for the chance of every outcome instead of one answer and averages over questions.}
\label{tab:repair}
\end{table}

\paragraph{Menu first, with the other two models.}
Table~\ref{tab:menuall} repeats Table~\ref{tab:menu} for Sonnet and Haiku.
With the menu decision from the fixed rates, the single answers of both come within \MenuTvMin{} to \MenuTvMax{} points of the people's shares.
The menu-first forecast of Sonnet has a lower error than the fixed rates in both groups, as that of Opus does.
That of Haiku has a higher error among developers and about the same error among general users, since its probabilities for the options are no better than the rates.

\begin{table}[H]
\centering\small
\setlength{\tabcolsep}{4pt}
\begin{tabular}{@{}lrrrrrr@{}}
\toprule
 & \multicolumn{3}{c}{Developers} & \multicolumn{3}{c}{General users} \\
\cmidrule(lr){2-4}\cmidrule(l){5-7}
 & Distance & Error & Against fixed rates & Distance & Error & Against fixed rates \\
\midrule
\multicolumn{7}{@{}l}{\emph{Sonnet 5.6}} \\
One answer & 14.8 & 0.79 & 0.25 \;[0.19, 0.30] & 30.3 & 1.32 & 0.56 \;[0.50, 0.61] \\
Menu from rates, then its answer & 4.6 & 0.63 & 0.09 \;[0.05, 0.12] & 5.0 & 0.90 & 0.14 \;[0.11, 0.16] \\
Menu from rates, then its probabilities & 8.6 & 0.52 & \ensuremath{-}0.03 \;[\ensuremath{-}0.05, \ensuremath{-}0.01] & 3.4 & 0.74 & \ensuremath{-}0.03 \;[\ensuremath{-}0.04, \ensuremath{-}0.01] \\
Its stated forecast for both & 9.8 & 0.51 & \ensuremath{-}0.04 \;[\ensuremath{-}0.06, \ensuremath{-}0.01] & 21.1 & 0.80 & 0.04 \;[0.01, 0.07] \\
Corrected menu, then its answer & 3.5 & 0.63 & 0.09 \;[0.04, 0.13] & 5.9 & 0.93 & 0.16 \;[0.13, 0.19] \\
Its corrected forecast for both & 3.7 & 0.50 & \ensuremath{-}0.05 \;[\ensuremath{-}0.07, \ensuremath{-}0.03] & 4.9 & 0.74 & \ensuremath{-}0.03 \;[\ensuremath{-}0.04, \ensuremath{-}0.02] \\
Rates for both, no model & 4.7 & 0.55 & -- & 3.4 & 0.77 & -- \\
\midrule
\multicolumn{7}{@{}l}{\emph{Haiku 5.5}} \\
One answer & 16.7 & 0.90 & 0.35 \;[0.30, 0.41] & 31.6 & 1.38 & 0.61 \;[0.56, 0.67] \\
Menu from rates, then its answer & 5.3 & 0.71 & 0.16 \;[0.13, 0.20] & 4.0 & 0.93 & 0.16 \;[0.14, 0.19] \\
Menu from rates, then its probabilities & 17.7 & 0.59 & 0.04 \;[0.03, 0.06] & 7.1 & 0.77 & 0.00 \;[\ensuremath{-}0.01, 0.01] \\
Its stated forecast for both & 21.6 & 0.60 & 0.05 \;[0.03, 0.06] & 21.7 & 0.82 & 0.05 \;[0.03, 0.07] \\
Corrected menu, then its answer & 4.5 & 0.74 & 0.19 \;[0.15, 0.22] & 4.8 & 0.96 & 0.20 \;[0.17, 0.23] \\
Its corrected forecast for both & 3.9 & 0.55 & 0.00 \;[\ensuremath{-}0.01, 0.01] & 5.0 & 0.77 & 0.00 \;[0.00, 0.01] \\
Rates for both, no model & 4.7 & 0.55 & -- & 3.4 & 0.77 & -- \\
\bottomrule
\end{tabular}
\caption{Simulated users that decide about the menu first, for the other two models. Columns as in Table~\ref{tab:menu}.}
\label{tab:menuall}
\end{table}

\paragraph{Forecasts of a redirecting answer.}
Table~\ref{tab:forecast} has the details of Section~\ref{sec:predict}.
For every model, the share of redirecting answers is higher in the quarter of the questions with the highest forecast than in the quarter with the lowest.
For Opus it is about four times as high among developers and about three times as high among general users.

\begin{table}[H]
\centering\small
\begin{tabular}{@{}lrrrrrrr@{}}
\toprule
 & & \multicolumn{2}{c}{AUC} & \multicolumn{3}{c}{Redirecting answers (\%)} & \\
\cmidrule(lr){3-4}\cmidrule(lr){5-7}
 & Questions & Forecast & Classifier & All & Lowest quarter & Highest quarter & Kept (\%) \\
\midrule
\multicolumn{8}{@{}l}{\emph{Developers}} \\
Haiku 5.5 & 862 & 0.64 \;[0.60, 0.68] & 0.65 & 30 & 18 & 46 & 85 \\
Sonnet 5.6 & 862 & 0.73 \;[0.69, 0.77] & 0.65 & 30 & 13 & 56 & 89 \\
Opus 5.6 & 860 & 0.74 \;[0.69, 0.78] & 0.65 & 30 & 13 & 57 & 89 \\
\midrule
\multicolumn{8}{@{}l}{\emph{General users}} \\
Haiku 5.5 & 1{,}394 & 0.62 \;[0.59, 0.65] & 0.59 & 45 & 28 & 54 & 85 \\
Sonnet 5.6 & 1{,}394 & 0.67 \;[0.64, 0.70] & 0.59 & 45 & 24 & 62 & 86 \\
Opus 5.6 & 1{,}391 & 0.69 \;[0.66, 0.71] & 0.59 & 45 & 21 & 66 & 88 \\
\bottomrule
\end{tabular}
\caption{Which questions will redirect the agent, according to language models that were asked for the probability of every outcome. The classifier is scored on the same questions, except one question to developers for which it has no score. The shares of redirecting answers are given for all questions and for the quarters with the lowest and the highest forecast. ``Kept'' is the share of all redirecting answers that remain if the lowest quarter of the questions is dropped.}
\label{tab:forecast}
\end{table}

\paragraph{How many answers the correction needs.}
Table~\ref{tab:few} fits the correction of Equation~\ref{eq:correct} on ever fewer calls.
With 10 calls it does harm in many splits, with 40 it helps in more than nine of ten splits, and with 80 it reaches about four fifths of the gain that 280 calls bring.
The plain shares of the same calls never do better than the fixed rates, so the gain comes from the forecasts and not from the additional answers alone.

\begin{table}[H]
\centering\small
\setlength{\tabcolsep}{5pt}
\begin{tabular}{@{}rrrrrrr@{}}
\toprule
 & & \multicolumn{3}{c}{Corrected forecast} & \multicolumn{2}{c}{Shares of the same calls} \\
\cmidrule(lr){3-5}\cmidrule(l){6-7}
Calls & Questions & Distance & Log gain & Above 0 (\%) & Distance & Log gain \\
\midrule
\multicolumn{7}{@{}l}{\emph{Developers}} \\
10 & 14 & 12.4 & 0.03 \;[\ensuremath{-}0.10, 0.11] & 71 & 14.0 & \ensuremath{-}0.11 \\
20 & 29 & 9.6 & 0.06 \;[\ensuremath{-}0.01, 0.12] & 88 & 10.6 & \ensuremath{-}0.07 \\
40 & 58 & 7.5 & 0.09 \;[0.04, 0.13] & 97 & 8.1 & \ensuremath{-}0.05 \\
80 & 115 & 5.9 & 0.10 \;[0.07, 0.14] & 100 & 6.3 & \ensuremath{-}0.04 \\
160 & 230 & 4.7 & 0.11 \;[0.08, 0.14] & 100 & 5.0 & \ensuremath{-}0.04 \\
280 & 402 & 4.0 & 0.12 \;[0.09, 0.14] & 100 & 4.3 & \ensuremath{-}0.03 \\
\midrule
\multicolumn{7}{@{}l}{\emph{General users}} \\
10 & 23 & 17.2 & \ensuremath{-}0.06 \;[\ensuremath{-}0.19, 0.06] & 40 & 17.9 & \ensuremath{-}0.14 \\
20 & 47 & 13.0 & 0.02 \;[\ensuremath{-}0.07, 0.09] & 66 & 13.4 & \ensuremath{-}0.10 \\
40 & 93 & 9.5 & 0.06 \;[0.01, 0.11] & 91 & 9.9 & \ensuremath{-}0.06 \\
80 & 186 & 7.2 & 0.08 \;[0.05, 0.11] & 98 & 7.5 & \ensuremath{-}0.04 \\
160 & 372 & 5.8 & 0.09 \;[0.07, 0.11] & 100 & 6.0 & \ensuremath{-}0.03 \\
280 & 651 & 4.8 & 0.10 \;[0.08, 0.12] & 100 & 5.0 & \ensuremath{-}0.02 \\
\bottomrule
\end{tabular}
\caption{How many real answers the correction needs, for the forecasts of Opus 5.6. The people are split into two random halves 400 times. The correction is fitted on the given number of calls from one half and tested on the whole other half. ``Distance'' is the total variation distance from the shares of the tested people, in points. ``Log gain'' is taken against the fixed rates, with the range of the middle 80\% of the splits in brackets, and ``above 0'' is the share of splits with a gain. The last two columns use the plain shares of the same calls as the forecast.}
\label{tab:few}
\end{table}

\paragraph{Three readings of a typed answer.}
Among general users, \ReadFieldGen{} of the questions were answered in the text field of the question.
With the messages that answered the question after it was closed, the share of typed answers is \ReadAnswersGen, and with every message that followed a closed question, as in the main text, it is \ReadAllGen.
For developers the three shares are \ReadFieldDev, \ReadAnswersDev{} and \ReadAllDev.
The share of questions in which the person left the menu is \ReadOffDev{} and \ReadOffGen{} in every reading.
If only the text field counted, redirecting answers would make up \ReadRedFieldDev{} of the questions to developers and \ReadRedFieldGen{} of those to general users, instead of \DevRedirect{} and \GenRedirect.

\paragraph{Other readings of a redirecting answer.}
Two choices enter the share of redirecting answers.
The first concerns typed answers that take the first option and change it.
We count them as redirecting, since the agent has to do something else than it proposed.
They are \DefAmendFirstDev{} of the amended answers of developers and \DefAmendFirstGen{} of those of general users.
If they count as confirming, the share of redirecting answers falls from \DevRedirect{} to \DefRedirectDev{} among developers and from \GenRedirect{} to \DefRedirectGen{} among general users.
The second is the reference point.
The developers' cases of Section~\ref{sec:default} come from \AloneDevPeople{} people, \AloneDevTop{} of them from one, and without that person the first option is the agent's course in \AloneDevRest{} of them.
An answer that departs from the first option may still be what the agent would have done, and the reverse.
As an illustration, let the agent take its first option as often as in the unanswered questions in which it went on with one of its options (\AloneDev{} and \AloneGen, Section~\ref{sec:default}).
Let it take each of the others equally often otherwise, whatever the person answers.
An amended or a new answer always differs from the agent's course, and a question left open counts as no difference.
Then the answer would differ from the agent's course in \DefDiffersDev{} of the questions to developers and in \DefDiffersGen{} of those to general users.
An agent whose course goes with the person's answer more often than this differs from it less often.

\paragraph{Identified people.}
\DevIds{} of the \DevPeople{} developers carry the user identifier of the log.
Among them alone, the first option is confirmed in \IdConfirm{} of the questions, \IdRedirect{} of the answers redirect the agent, and \IdOpen{} leave the question open.
Between questions to the same person, the mark goes with \IdMark{} points more clicks on the first option (SE \IdMarkSE).
The shares of first options in the earlier and the later half of a person's questions correlate at \IdTime{} [\IdTimeLo, \IdTimeHi].
The record of five earlier answers in Section~\ref{sec:rule} uses identified people only.
Among the test calls, \TestIdsDev{} of the \TestPeopleDev{} developers are identified.

\paragraph{Which data enter where.}
Several quantities of the main text are fitted before they are tested.
Table~\ref{tab:splits} lists what each of them has seen.
No quantity is tested on a person from whom it was estimated.
The calls of the condition with a record, one for each of its \HistN{} developers, are set aside together with the test calls.

\begin{table}[H]
\centering\small
\begin{tabular}{@{}p{0.30\textwidth}p{0.36\textwidth}p{0.26\textwidth}@{}}
\toprule
Quantity & Estimated on & Used on \\
\midrule
Fixed rates & all questions outside the test calls, without those of the person & test questions \\
Correction with four numbers (Equation~\ref{eq:correct}) & test questions of one random half of the people & test questions of the other half, 100 splits \\
Correction from few calls (Table~\ref{tab:few}) & 10 to 280 calls of one half & test questions of the other half, 400 splits \\
Cut-off for skipping calls & test calls of one half & test calls of the other half, 100 splits \\
Correction of $\rho$ with two numbers & test questions of four fifths of the people & test questions of the other fifth \\
Weight $w$ of one decision per call & calls with several questions outside the test calls, without those of the person & test calls with several questions \\
Classifier & all questions of four fifths of the people & all questions of the other fifth \\
\bottomrule
\end{tabular}
\caption{Which data enter where.}
\label{tab:splits}
\end{table}

\paragraph{Details of the forecasts.}
A model states percentages for each option, for typing and for no answer.
They are divided by their sum, and values below 0.5\% are raised to 0.5\% before the final division.
Numbers beyond the listed options are dropped, and a missing number counts as zero.
At most two of the \SimCalls{} calls per model have no usable forecast, and they are left out for that model.
One more reply of Opus lacks the forecast for one of the four questions of its call; the other three are scored, and the call is left out of Table~\ref{tab:pattern}.
With the real rates stated as well, a few more replies were unusable.
In Figure~\ref{fig:repair} and Table~\ref{tab:repair}, a distance is measured on the questions for which the model has a usable reply in that condition and also a usable single answer and forecast without the rates.
For the forecasts with the rates stated, these are 861, 851 and 860 questions to developers (Haiku, Sonnet, Opus) and 1{,}364, 1{,}393 and 1{,}391 to general users.
The shares of Table~\ref{tab:repair} use every usable reply of their condition, at most three questions more.
Ties for the most likely option go to the earlier option.
For the fixed rates, a mark on any option counts as marked, and the menus of each length form their own group.
The correction of Equation~\ref{eq:correct} minimizes the negative log-likelihood plus $\tfrac12\big[(a-1)^2 + \tfrac14\sum_g \beta_g^2\big]$ over $a$ and the three shifts $\beta_g$ for a later option, a typed answer and no answer.
In Table~\ref{tab:value}, the ``shares of the other people'' give the first option, all later options together, typing and silence the shares of the half on which the correction is fitted, with the share of the later options divided evenly among them.
Half a count is added to each of the four shares, here and in Table~\ref{tab:few}, so that no outcome gets a chance of zero.
The forecasts cover 862 questions to developers for Haiku and Sonnet and 860 for Opus, and 1{,}394 questions to general users, 1{,}391 for Opus.
One reply of Haiku names the only question of its call twice, and the first entry counts.
Another leaves out the third question of its call, which is not scored for its single answers.

\paragraph{Models that ask more or less often.}
Table~\ref{tab:models} lists the \GenModels{} models of Section~\ref{sec:askrate}, from the one that asks in the most sessions to the one that asks in the fewest.
In Section~\ref{sec:askrate}, the share of each kind of answer is regressed on indicators for the model and for the half-month, and the model effects are the adjusted shares of Table~\ref{tab:models}.
The slopes come from a regression of these shares on the share of sessions with a question, weighted by the number of questions.
Their intervals come from 400 draws that weight people and models at random.
The spread between models is the standard deviation of the adjusted shares after the sampling variance is taken out.
The release was drawn so that each model has 312 or 313 sessions, and the models entered the platform at different times, so that a half-month contains between 1 and 28 of them.

\begin{table}[t]
\centering\small
\begin{tabular}{@{}lrrrrr@{}}
\toprule
Model & Questions & Asks in & Confirms & Redirects & Leaves open \\
\midrule
Inkling 2 Small & 664 & 57 \;(3) & 36 \;(3) & 44 \;(3) & 20 \;(3) \\
MiniMax-M3 & 897 & 54 \;(3) & 31 \;(2) & 44 \;(3) & 26 \;(3) \\
GPT-6 Luna & 575 & 50 \;(3) & 36 \;(2) & 56 \;(3) & 9 \;(2) \\
MiMo-V2.6-Flash & 515 & 47 \;(3) & 33 \;(3) & 49 \;(3) & 19 \;(3) \\
MiMo-V2.6-Pro & 501 & 43 \;(3) & 38 \;(3) & 47 \;(3) & 16 \;(3) \\
GLM-5.3-Flash & 450 & 42 \;(3) & 31 \;(3) & 45 \;(3) & 23 \;(3) \\
GLM-5.3 & 478 & 41 \;(3) & 29 \;(3) & 45 \;(4) & 25 \;(3) \\
Muse Ember & 527 & 38 \;(3) & 29 \;(3) & 41 \;(4) & 29 \;(4) \\
Qwen3.7-Max & 437 & 38 \;(3) & 41 \;(4) & 47 \;(4) & 11 \;(2) \\
Qwen3.8-Max & 410 & 38 \;(3) & 31 \;(3) & 42 \;(3) & 26 \;(4) \\
Gemini 4 Carbon & 343 & 37 \;(3) & 43 \;(3) & 48 \;(4) & 9 \;(3) \\
Muse Wonder & 499 & 37 \;(3) & 30 \;(3) & 47 \;(3) & 23 \;(4) \\
Claude Haiku 5.5 & 356 & 36 \;(3) & 28 \;(4) & 39 \;(3) & 32 \;(4) \\
Kimi K3 & 326 & 33 \;(3) & 31 \;(4) & 48 \;(4) & 21 \;(4) \\
DeepSeek-V4-Pro & 391 & 31 \;(3) & 27 \;(4) & 46 \;(4) & 26 \;(4) \\
DeepSeek-V4.1-Flash & 303 & 29 \;(3) & 29 \;(3) & 42 \;(4) & 30 \;(4) \\
LongCat 2.0 & 265 & 27 \;(3) & 28 \;(5) & 49 \;(5) & 23 \;(4) \\
Mistral Large 4 & 275 & 26 \;(2) & 23 \;(3) & 44 \;(4) & 34 \;(5) \\
Claude Sonnet 5.5 & 225 & 24 \;(2) & 37 \;(4) & 45 \;(4) & 18 \;(4) \\
GPT-6.1 Terra & 227 & 24 \;(2) & 34 \;(3) & 48 \;(4) & 18 \;(4) \\
Gemini 4 Neon & 175 & 20 \;(2) & 43 \;(4) & 44 \;(4) & 13 \;(4) \\
Grok 4.6 & 182 & 19 \;(2) & 22 \;(4) & 58 \;(5) & 20 \;(5) \\
GPT-6.2 Astra & 157 & 17 \;(2) & 36 \;(5) & 51 \;(5) & 13 \;(4) \\
Claude Opus 5.5 & 179 & 15 \;(2) & 37 \;(5) & 48 \;(4) & 15 \;(5) \\
Claude Fable 5.2 & 189 & 14 \;(2) & 35 \;(5) & 48 \;(6) & 17 \;(5) \\
Ergo 1.0 & 97 & 14 \;(2) & 38 \;(6) & 45 \;(6) & 17 \;(7) \\
Grok 4.7 & 126 & 14 \;(2) & 33 \;(5) & 51 \;(5) & 17 \;(5) \\
MiniMax-M2.7 & 119 & 13 \;(2) & 33 \;(9) & 29 \;(9) & 38 \;(9) \\
Gemma 4 31B & 89 & 13 \;(2) & 32 \;(9) & 44 \;(9) & 24 \;(8) \\
Nemotron 3.5 Super VL 120B & 126 & 12 \;(2) & 32 \;(6) & 47 \;(5) & 21 \;(6) \\
GPT-6.2 Sol & 85 & 12 \;(2) & 23 \;(4) & 61 \;(6) & 15 \;(5) \\
Gemini 3.8 Flash & 75 & 10 \;(2) & 35 \;(7) & 44 \;(6) & 21 \;(7) \\
\bottomrule
\end{tabular}
\caption{The \GenModels{} models of Agent Arena: the share of sessions in which each asks at least one question, and what general users answer, in per cent of its questions and adjusted for the date. Standard errors in parentheses, from resampling people.}
\label{tab:models}
\end{table}

\paragraph{The trained classifier.}
The classifier of Section~\ref{sec:predict} averages the ranks of three models.
Two are gradient-boosted trees, one on word features of the question, the options and the person's latest message, the other on multilingual sentence embeddings of the same texts \citep{wang2024e5}.
The third is a penalized logistic regression on the embeddings.
All three also see the number of options and of questions, the mark, the lengths of the texts, the turn, the number of earlier calls, and the amount of work since the last message.
The last feature is how often the asking model was redirected by the people in the training data.
People are split into five groups, and each group is scored by models that were trained on the other four.
The penalty is chosen within the training data.
One by one, the models reach an AUC of \PredSingleDevMin{} to \PredSingleDevMax{} among developers and of \PredSingleGenMin{} to \PredSingleGenMax{} among general users.
The average is better than each of them.
For ten questions to developers the classifier has no score.
One of them is a test question: it is left out of the AUC of the classifier in Table~\ref{tab:forecast} and receives the mean score in the comparison of calls.

\paragraph{Questions in running text.}
Agents also ask without a menu, by ending a message with a question.
The developers' log holds \TextN{} English messages of this kind to \TextPeople{} people.
We looked at how the reply begins.
Of the replies to \TextOffers{} offers to act (``Want me to \ldots?'', ``Shall I \ldots?''), \TextOffersGo{} open with a go-ahead, such as ``yes'' or ``do it'', and have at most six words, and another \TextOffersMore{} open with a go-ahead and say more.
Only \TextOffersNo{} open with a no.
A reply counts as a go-ahead or as a no by a short list of opening words.
As with menus, people rarely answer an offer with a plain refusal.

\section{The measures in formulas}
\label{app:math}

This appendix writes out the measures of the main text and derives the identities on which they rest.
A question has the options $1,\dots,J$ and two outcomes off the menu, a typed answer ($T$) and no answer ($N$).
A forecast $q$ gives each of these $J+2$ outcomes a probability, and $\ell(q)=q_T+q_N$ is its chance of leaving the menu.

\paragraph{The order of the split.}
Equation~\ref{eq:two} moves the decision about the menu first and holds the people's choice on the menu fixed.
The other order holds the choice of the simulated user fixed:
\begin{equation}
  m_S f_S - m_H f_H \;=\; (m_S - m_H)\,f_S \;+\; m_H\,(f_S - f_H) .
  \label{eq:twoalt}
\end{equation}
The part for staying on the menu differs between the two orders by $(m_S-m_H)(f_S-f_H)$.
This product is positive when a simulated user stays more often than people and also takes the first option more often once it stays, as every model does in both groups (Table~\ref{tab:two}).
Of the two orders, Equation~\ref{eq:two} therefore assigns less to staying.
In the order of Equation~\ref{eq:twoalt}, staying accounts for \AltMenuDevOpus{} of the \GapDevOpus{} points of Opus among developers and for \AltMenuGenOpus{} of the \GapGenOpus{} points among general users.

\paragraph{The three parts of the log gain.}
Let $o$ be the outcome that occurred.
The logarithm of its probability is a sum of two terms, one for each decision:
\begin{equation}
  \log q_o \;=\;
  \begin{cases}
    \log\big(1-\ell(q)\big) + \log\dfrac{q_o}{1-\ell(q)} & \text{if $o$ is an option,}\\[2ex]
    \log \ell(q) + \log\dfrac{q_o}{\ell(q)} & \text{if $o$ is $T$ or $N$.}
  \end{cases}
  \label{eq:chain}
\end{equation}
The first term in each line scores the chance of leaving the menu.
The second scores the option among those who stay, or the split between typing and silence among those who leave.
The log gain is the average of $\log q_o-\log b_o$ over the questions, where $b$ are the fixed rates, and so it is the sum of the average differences of these three terms.
A term counts as zero in the questions that take the other branch, and all three averages run over all questions.
These are the three parts of Table~\ref{tab:value}.

The menu-first forecast of Equation~\ref{eq:first} has $\ell(q)=b_T+b_N$ and $q_T/\ell(q)=b_T/(b_T+b_N)$ in every question.
Its parts for leaving and for the split are therefore zero, and its part for the options is that of the stated forecast, because $q_j/(1-\ell(q))=p_j/\sum_i p_i$.
Its log gain over the fixed rates is thus the option part of the model.

\paragraph{Agreement favours a rule over a faithful user.}
Take one situation, and the people and simulated users who click an option in it.
A person clicks option $j$ with probability $h_j$, and a simulated user clicks it with probability $r_j$, independently of the person.
The two agree with probability
\begin{equation}
  \sum_j h_j r_j \;\le\; \max_j h_j ,
  \label{eq:agree}
\end{equation}
since the left side is an average of the $h_j$ with the weights $r_j$.
The bound is reached by the rule that always clicks the option that people click most often in this situation.
A faithful simulated user has $r=h$ and agrees with probability $\sum_j h_j^2$.
This is below $\max_j h_j$ unless all options that people click are clicked equally often.
A rule that clicks the most frequent option of every situation therefore agrees with people at least as often as a faithful simulated user, also on average over situations.
The first-option rule is this rule wherever the first option is the most frequent click, and in the pooled questions of every row of Table~\ref{tab:positions} it is.
This is why Section~\ref{sec:rule} uses agreement for the prediction of one person's click only, and why shares and probabilities are scored against fixed rates.

\paragraph{The error of the distribution behind an answer.}
Write the answer of a model to one question as a vector $X$ with a one for the outcome and zeros elsewhere, drawn from a distribution $q$, and write $y$ for the vector of what the person did.
Since $X\cdot X=1$ and the mean of $X$ is $q$,
\begin{equation}
  \mathrm{E}\,\lVert X-y\rVert^2 \;=\; \lVert q-y\rVert^2 + \big(1-\lVert q\rVert^2\big) .
  \label{eq:oneanswer}
\end{equation}
The expected squared error of one answer is the squared error of the distribution behind it plus a term that depends only on how spread out that distribution is.
For two independent answers $X_1$ and $X_2$ to the same request, both drawn from $q$,
\begin{equation}
  \mathrm{E}\,\big[(X_1-y)\cdot(X_2-y)\big] \;=\; (q-y)\cdot(q-y) \;=\; \lVert q-y\rVert^2 ,
  \label{eq:twoanswers}
\end{equation}
so their product estimates the error of the distribution without bias, and needs no knowledge of $q$.
The difference between the two expressions, $1-\lVert q\rVert^2$, is the probability that two answers differ.
In a sample the identity is exact, question by question:
\begin{equation}
  \tfrac12\big(\lVert X_1-y\rVert^2+\lVert X_2-y\rVert^2\big) - (X_1-y)\cdot(X_2-y) \;=\; \tfrac12\lVert X_1-X_2\rVert^2 ,
\end{equation}
which is one if the two answers differ in their outcome and zero if they do not; all typed answers count as one outcome.
The part of the error that Section~\ref{sec:repair} assigns to the format is therefore the share of questions in which the second run gave another outcome (\SwitchAgainDev{} and \SwitchAgainGen, Section~\ref{sec:why}).

\paragraph{One decision for the whole call.}
A call has $n\ge 2$ questions, and $m_i$ is the chance that an option is clicked in question $i$, taken from the fixed rates.
With separate draws, an option is clicked in every question with probability $\prod_i m_i$ and in none with probability $\prod_i (1-m_i)$.
With one shared draw, a single number $U$ is drawn uniformly between zero and one, and an option is clicked in question $i$ if $U<m_i$.
Then an option is clicked in every question with probability $\min_i m_i$ and in none with probability $1-\max_i m_i$.
A call that uses the shared draw with probability $w$ and separate draws otherwise is mixed with probability
\begin{equation}
  M(w) \;=\; w\,\big(\max_i m_i-\min_i m_i\big) \;+\; (1-w)\,\big(1-\prod_i m_i-\prod_i (1-m_i)\big) .
  \label{eq:shared}
\end{equation}
Each question keeps its own chance $m_i$ for every $w$, so the weight changes only how the questions of a call go together.
When all $m_i$ are equal and lie strictly between zero and one, $w$ is the correlation between the decisions about two questions of the same call.
We take the $w$ between zero and one at which the expected number of mixed calls comes closest to the observed number.
If $M_d(0)$ and $M_d(1)$ are the values of Equation~\ref{eq:shared} for call $d$ at $w=0$ and $w=1$, and $x_d$ is one if the call was mixed and zero otherwise, the two numbers are equal at
\begin{equation}
  \hat w \;=\; \frac{\sum_d M_d(0)-\sum_d x_d}{\sum_d M_d(0)-\sum_d M_d(1)} ,
  \label{eq:what}
\end{equation}
and a value outside the range from zero to one is set to the nearer end of it.
No term of the denominator is negative, since $\prod_i m_i\le\min_i m_i$ and $\prod_i(1-m_i)\le 1-\max_i m_i$, and the estimate needs their sum to be positive.
The sums run over the calls with several questions outside the test calls.
The two values of $w$ in Section~\ref{sec:together} use all of these calls.
For a test call, the calls of its person are left out, and so are that person's answers in the fixed rates.

\end{document}